\documentclass[10pt,twocolumn]{article}
\usepackage[margin=0.78in]{geometry}
\usepackage{amsmath,amssymb,amsthm}
\usepackage{graphicx}
\usepackage{booktabs}
\usepackage{multirow}
\usepackage{xcolor}
\usepackage{algorithm}
\usepackage{algpseudocode}
\usepackage[protrusion=true,expansion=false]{microtype}
\usepackage{enumitem}
\usepackage{stfloats}
\usepackage{hyperref}
\hypersetup{colorlinks=true, linkcolor=blue!60!black, citecolor=blue!60!black, urlcolor=blue!60!black}

\newtheorem{proposition}{Proposition}
\newtheorem{theorem}{Theorem}
\newtheorem{corollary}{Corollary}

\newcommand{\E}{\mathbb{E}}
\newcommand{\calE}{\mathcal{E}}
\newcommand{\calR}{\mathcal{R}}
\newcommand{\calV}{\mathcal{V}}
\newcommand{\calC}{\mathcal{C}}
\newcommand{\wnorm}{w_{\mathrm{norm}}}
\newcommand{\kmin}{k_{\min}}
\newcommand{\wmin}{w_{\min}}
\newcommand{\Dmax}{D_{\max}}

\title{\textbf{LuckySpec: Window-Aware Expert Pruning for Speculative Decoding in Sparse Mixture-of-Experts Models}}

\author{
  Liangrui Li \\
  Independent Researcher \\
  \texttt{kuankuanllr@gmail.com}
}
\date{}

\begin{document}
\maketitle

\begin{abstract}
Speculative verification in sparse mixture-of-experts (MoE) language models activates an expanding union of distinct experts as the verification window grows, inflating device memory traffic.
We introduce \mbox{\textbf{LuckySpec}}, a training-free verification framework with two modular components.
First, \texttt{CoPrune} retains each token's top-$\kmin$ routed core experts, reuses window core experts at zero marginal expert-weight fetch cost, and selects residual experts by aggregate normalized routing utility with weight-sum-preserving renormalization.
Second, \texttt{DriftGuard} optionally relaxes draft acceptance using a bidirectional protected-vocabulary mask and an $O(1)$-memory bounded leaky-integrator ledger of clipped log-probability deficits.
On a single RTX PRO 6000 Blackwell GPU running Qwen3.8-125B (Qwen3.8-Flash-Next, 512 experts, top-10), pruning alone (\texttt{LuckySpec-Prune}) increases decode throughput by 18.7--20.1\% over unpruned speculative decoding across Full GSM8K, HumanEval, and MATH-500 ($488.9 \to 583.4$, $549.4 \to 659.6$, and $493.4 \to 585.7\text{ tok/s}$) while matching aggregate accuracy ($1{,}138/1{,}319$, $154/164$, and $369/500$ vs.\ $1{,}137/1{,}319$, $152/164$, and $368/500$), and \texttt{LuckySpec-Full} reaches $619$--$712\text{ tok/s}$ under workload-dependent accuracy trade-offs.
On a 24\,GiB NVIDIA L4 running Qwen4-35B-A3B in Strata, \texttt{LuckySpec-Prune} adds 5.9--12.3\% decode throughput over a distilled 32K-vocab MTP drafter with near-baseline accuracy, and our zero-training \texttt{CoPrune+}/\texttt{DriftGuard+} extensions lift standalone L4 decode gains to 20.8--33.0\%, cut PCIe misses by 86.2\% within-run (80.0\% vs.\ unpruned) under a restricted 5,120-slot expert cache at 96\% GSM8K, and turn $B{=}8$ concurrent speculative serving from a 10.9\% slowdown into a 7.1\% gain over batch autoregressive decoding.
\end{abstract}

\section{Introduction}
\label{sec:intro}

Speculative decoding~\cite{leviathan2023speculative,chen2023accelerating} and modern draft-side methods such as SpecInfer~\cite{miao2024specinfer}, EAGLE-3~\cite{li2025eagle3}, DFlash~\cite{zlab2025dflash}, and native Multi-Token Prediction (MTP) heads~\cite{deepseek2024v3,basalt2026} substantially accelerate single-stream LLM generation.
Their verification efficiency relies on a classic roofline property of \emph{dense} Transformers: during batch-1 decoding, verifying $T$ candidate tokens reads each dense feed-forward weight matrix once from device DRAM, amortizing memory traffic across $T$ so that $T_{\text{verify}}(T) \approx T_{\text{verify}}(1)$ below the compute ridge point.

Modern open-weight models, however, increasingly adopt \emph{ultra-sparse, fine-grained MoE} architectures~\cite{shazeer2017outrageously,fedus2022switch,deepseek2024v3,yang2025qwen3}, including Qwen3-30B-A3B ($E{=}128, k{=}8$), Qwen3.5/3.6/4-35B-A3B ($E{=}256, k{=}8{+}1$ shared), and Qwen3.8-125B (Qwen3.8-Flash-Next, $E{=}512, k{=}10{+}1$ shared).
In this regime ($k / E \le 0.06$), parallel verification hits an expert-union bottleneck we term the \textbf{MoE Coupon-Collector Wall}: verifying a $T$-token window requires each MoE layer to fetch the \emph{union} $U_l(T) = \bigcup_{t=0}^{T-1} \calE_t$ of all distinct routed experts across the window, which acts as a direct proxy for routed-expert device memory traffic.
For $E{=}512, k{=}10$ on a single RTX PRO 6000 Blackwell GPU (SM120, 96\,GiB GDDR7), expanding the verification window from $T{=}1$ (plain autoregressive decoding, $5.09\text{ ms/win}$, $10$ experts/layer) to $T_{\max}{=}8$ ($\bar{T}{=}5.47$, $34.80$ distinct experts/layer) and $T_{\max}{=}16$ ($\bar{T}{=}6.17$, $37.50$ distinct experts/layer) increases 48-layer verification latency by $+69.2\%$ ($8.61\text{ ms/win}$) and $+92.3\%$ ($9.79\text{ ms/win}$).
Consequently, unpruned speculative decode throughput peaks at $T_{\max}{=}8$ ($460.9\text{ tok/s}$ with profiling) and turns downward at $T_{\max}{\in}\{12,16\}$ ($437.4$--$438.2\text{ tok/s}$).

\begin{figure*}[t]
  \centering
  \includegraphics[width=\textwidth]{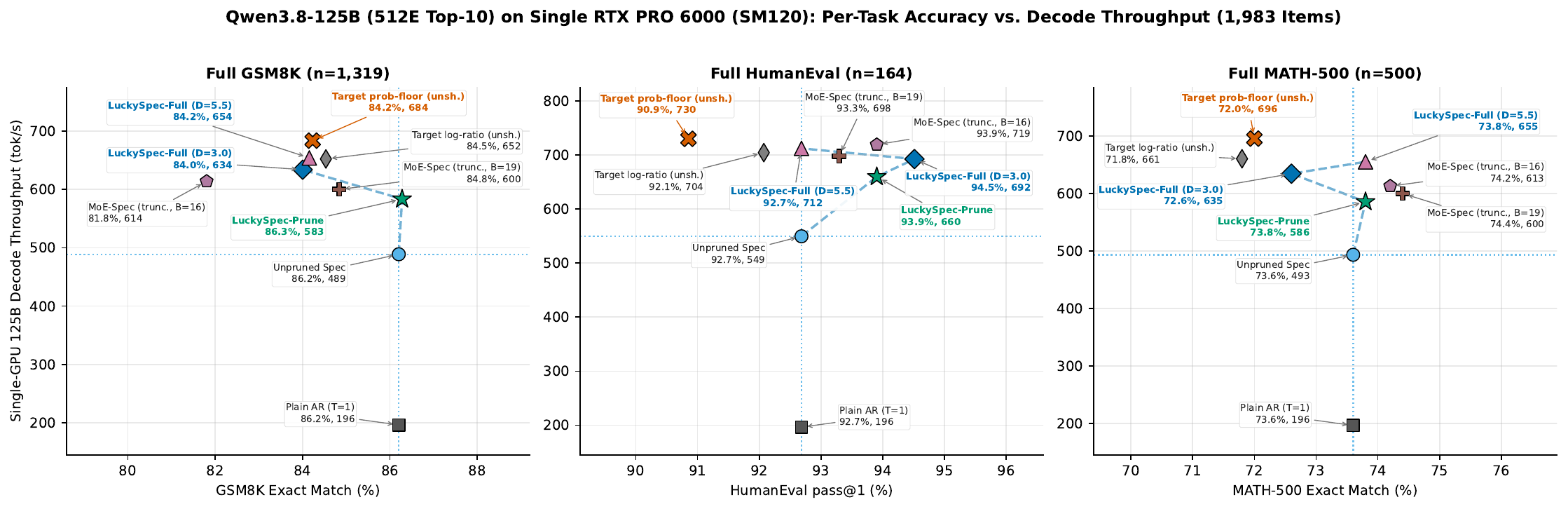}
  \caption{\textbf{Per-Task Accuracy and Decode Throughput on Single-GPU Qwen3.8-125B (RTX PRO 6000 Blackwell SM120, 1,983 Benchmark Items).}
  Across Full GSM8K ($n{=}1{,}319$), Full HumanEval ($n{=}164$), and Full MATH-500 ($n{=}500$), \texttt{LuckySpec-Prune} increases decode throughput by $+19.3\%$, $+20.1\%$, and $+18.7\%$ over unpruned speculative decoding while achieving $1{,}138/1{,}319$ ($86.3\%$), $154/164$ ($93.9\%$), and $369/500$ ($73.8\%$) correct answers vs.\ $1{,}137/1{,}319$ ($86.2\%$), $152/164$ ($92.7\%$), and $368/500$ ($73.6\%$) for the unpruned reference.
  Trade-offs vary by task: \texttt{MoE-Spec (trunc., $B{=}19$)} reaches $74.4\%$ at $600\text{ tok/s}$ on MATH-500 vs.\ $73.8\%$ at $586\text{ tok/s}$ for \texttt{LuckySpec-Prune}, whereas \texttt{MoE-Spec (trunc.)} scores $84.8\%$ ($B{=}19$) and $81.8\%$ ($B{=}16$) on GSM8K-1319 vs.\ $86.3\%$ for \texttt{LuckySpec-Prune} and $86.2\%$ for unpruned speculation. Unshielded target-distribution proxy baselines (\texttt{Target log-ratio} and \texttt{Target prob.-floor/ratio}, each paired with \texttt{CoPrune}) trade code and math accuracy for higher throughput.}
  \label{fig:pareto}
\end{figure*}

This memory-traffic growth exposes two coupled challenges during sparse MoE verification:
\begin{itemize}[leftmargin=1.3em, itemsep=2pt]
  \item \textbf{Relaxed acceptance alone increases expert fetches.} Relaxed verifiers~\cite{bachmann2025judge,holsman2025fuzzy,sun2026judi} aim to lengthen accepted spans, which increases mean verification window length $\bar{T}$. In our controlled Blackwell ablation (Section~\ref{sec:eval}), enabling \texttt{DriftGuard} without expert pruning raises $\bar{T}$ ($5.47 \to 6.05$) and accepted length ($4.46 \to 5.04$), inflating distinct experts per layer ($34.8 \to 37.6$) and verify latency ($8.72 \to 9.25\text{ ms/win}$, $+6.1\%$), limiting Bilingual-14 decode gain to $+6.5\%$ ($460.6 \to 490.8\text{ tok/s}$).
  \item \textbf{Global truncation risks outlier-token starvation, while unshielded relaxation permits critical-token substitutions.} Global top-$B$ expert truncation (the truncation variant of MoE-Spec~\cite{moespec2026}, without shortlist substitution) caps each layer at $B$ experts without per-token protection; in our evaluated truncation configurations, outlier tokens can lose their routed experts, reducing Full GSM8K-1319 accuracy to $84.8\%$ ($B{=}19$) and $81.8\%$ ($B{=}16$) vs.\ $86.3\%$ for \texttt{LuckySpec-Prune}, and degrading to $70.0\%$--$73.5\%$ at tight budgets ($B{\in}\{10,12\}$). Conversely, unshielded single-step target-distribution proxy rules allow low-deficit swaps on digits, operators, or control syntax, dropping HumanEval ($90.85\%$), MATH-500 ($71.8\%$--$72.0\%$), and a 100-item MATH-500 subset at a 4,096-token cap ($80/100$ vs.\ $88/100$ unpruned).
\end{itemize}

We address both bottlenecks with \textbf{LuckySpec}, a training-free verification framework making four contributions:
\begin{enumerate}[leftmargin=1.3em, itemsep=2pt]
  \item \textbf{Expert-Union Analysis (Section~\ref{sec:wall}):} Under i.i.d.\ routing, we derive the expected distinct-expert count and uniform upper bound across $E{\in}\{128,256,512\}$, connect $|U_l(T)|$ to an approximate verify-latency model, and profile all 48 layers of Qwen3.8-125B on Blackwell SM120.
  \item \textbf{\texttt{CoPrune} and \texttt{CoPrune+} (Section~\ref{sec:prune}):} We prove (Theorem~\ref{thm:coprune} and Corollary~\ref{cor:coprune_plus}) that retaining each token's top-$\kmin$ routed core experts, admitting all other window occurrences of core experts at zero marginal expert-weight fetch cost, selecting residual experts by aggregate normalized routing utility, and renormalizing kept routing weights optimizes the routing-weight Lagrangian objective while preserving per-token weight sums. Generalized fetch costs and position discounts extend the exact rule to partial-VRAM PCIe offload and concurrent small-batch serving.
  \item \textbf{\texttt{DriftGuard} and \texttt{DriftGuard+} (Section~\ref{sec:driftguard}):} We prove (Proposition~\ref{prop:redzone} and Theorem~\ref{thm:ledger}) that a bidirectional protected-vocabulary mask enforces token-level agreement with the verifier's pick on listed symbolic, numeric, and control categories, while an $O(1)$-memory leaky-integrator ledger bounds the discounted sum, sliding-window sum, and amortized asymptotic rate of clipped log-probability deficits.
  \item \textbf{Cross-Model, Cross-Engine, and Cross-Hardware Evaluation (Section~\ref{sec:eval} and Appendices~\ref{app:configs}--\ref{app:l4}):} We evaluate end-to-end decoding across two C++/CUDA engines and two GPU architectures: Basalt on Blackwell SM120 for Qwen3.8-125B ($2{,}083$ graded items) and Qwen3.8/3.6-35B-A3B ($864$ graded items plus distilled \texttt{LLR-MTP}, DFlash, and Lossless Logit Regrafting draft-tree stacking), and Strata on a 24\,GiB NVIDIA L4 (SM89) for Qwen4-35B-A3B across native MTP, distilled \texttt{LLR-MTP-32K}, causal \texttt{EchoRoute} stacking, partial-VRAM cache offload, and small-batch serving, alongside PyTorch BF16 microbenchmarks and an unmodified vLLM 0.34.0 control.
\end{enumerate}

\section{Expert-Union Growth in Sparse MoE Verification}
\label{sec:wall}

Consider an MoE layer with $E$ routed experts, top-$k$ routing per token, and a verification window of $T$ tokens $\{x_0, \dots, x_{T-1}\}$. Let $\calE_t \subset \{0,\dots,E{-}1\}$ ($|\calE_t|{=}k$) be the experts selected by token $t$, and let $U(T) = \bigcup_{t=0}^{T-1} \calE_t$ be the set of distinct experts activated across the window.

\begin{proposition}[Expected Expert Union Under i.i.d.\ Routing]
\label{prop:wall}
Let $q_e \in [0,1]$ denote the marginal probability that a token activates expert $e$ ($\sum_{e=1}^E q_e = k$). Under i.i.d.\ routing across a window of $T$ tokens, the expected number of distinct activated experts is
\begin{equation}
\begin{aligned}
  \E\big[|U(T)|\big] &= \sum_{e=1}^{E}\Bigl(1 - (1 - q_e)^T\Bigr) \\
  &\le E\left(1 - \left(1 - \frac{k}{E}\right)^T\right),
\end{aligned}
  \label{eq:coupon}
\end{equation}
with equality at uniform routing $q_e = k/E$.
\end{proposition}

\begin{proof}
For each expert $e$, the indicator $Z_e = \mathbb{I}[e \in U(T)]$ equals $1$ iff at least one of the $T$ tokens selects $e$, giving $\Pr(Z_e{=}1) = 1 - (1 - q_e)^T$ under i.i.d.\ draws; linearity of expectation yields the first equality. Because $f(q) = 1 - (1-q)^T$ is concave on $[0,1]$, Jensen's inequality gives $\frac{1}{E}\sum_{e=1}^E f(q_e) \le f(\frac{1}{E}\sum_{e=1}^E q_e) = f(k/E)$, establishing the uniform upper bound.
\end{proof}

\paragraph{Approximate Latency Model and Memory-Traffic Proxy.}
Let $B_{\mathrm{exp}}$ denote the weight footprint (bytes) of one routed expert and $\mathrm{BW}_{\mathrm{mem}}$ the effective device DRAM bandwidth. In the single-stream bandwidth-bound regime where average token reuse per loaded expert $\bar{m}(T) = Tk / |U(T)|$ lies well below the compute ridge point, $|U_l(T)|$ serves as a first-order proxy for layer-$l$ routed-expert weight traffic, yielding the approximate verify-latency model
\begin{equation}
  T_{\mathrm{verify}}(T) \approx T_{\mathrm{attn+sh}}(T) + \sum_{l=0}^{L-1} \frac{B_{\mathrm{exp}}}{\mathrm{BW}_{\mathrm{mem}}} \cdot |U_l(T)|,
  \label{eq:latency_wall}
\end{equation}
where $T_{\mathrm{attn+sh}}(T)$ aggregates attention, shared-expert, dense-projection, and launch overheads. Real Zipfian and context-correlated routing lowers $|U_l(T)|$ below the i.i.d.\ uniform bound while retaining steep growth with $T$; when window length $T$ varies dynamically across steps, evaluating Eq.~\eqref{eq:coupon} at each window's realized $T$ and averaging matches the variable-window regime.

\begin{figure*}[t]
  \centering
  \includegraphics[width=\textwidth]{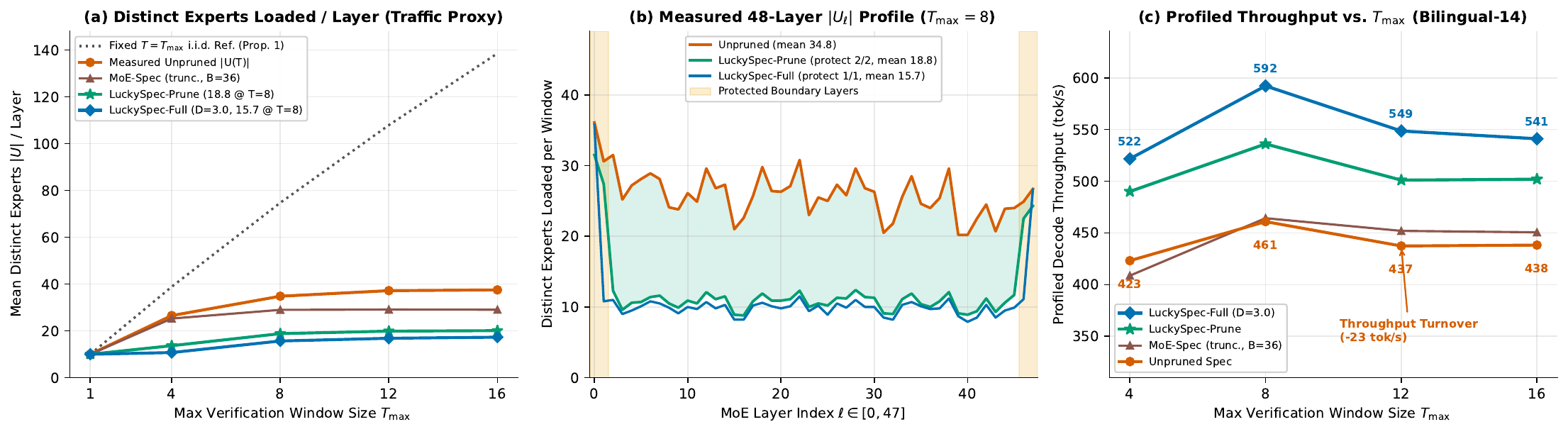}
  \caption{\textbf{Empirical Expert-Union Growth on Blackwell RTX PRO 6000 (Qwen3.8-125B, 48 Layers, Profiler Enabled).} \emph{(a)} Fixed-$T{=}T_{\max}$ i.i.d.\ uniform routing reference (Prop.~\ref{prop:wall}) vs.\ measured mean distinct experts $|U(T)|$ (proxy for routed-expert memory traffic) across $T_{\max}{\in}\{1,4,8,12,16\}$ (realized $\bar{T}{\in}\{1.0, 3.70, 5.47, 6.06, 6.17\}$): \texttt{LuckySpec-Prune} and \texttt{LuckySpec-Full} ($\Dmax{=}3.0$) reduce loaded experts to $52.9\%$ ($18.8/35.5$) and $41.6\%$ ($15.7/37.7$) of each run's pre-pruning expert count at $T_{\max}{=}8$. \emph{(b)} Measured 48-layer $|U_\ell|$ profile at $T_{\max}{=}8$ showing protected boundary layers ($l{\in}\{0,1,46,47\}$) and QSA-adjacent spikes. \emph{(c)} Profiled decode throughput vs.\ $T_{\max}$ on Bilingual-14: unpruned speculation turns over above $T_{\max}{=}8$ ($461 \to 437\text{ tok/s}$).}
  \label{fig:wall}
\end{figure*}

\paragraph{Empirical Profile on Blackwell SM120.}
Figure~\ref{fig:wall} plots the fixed-$T{=}T_{\max}$ i.i.d.\ uniform reference alongside 48-layer per-layer hardware telemetry on an RTX PRO 6000 Blackwell GPU (96\,GiB GDDR7, 100\% VRAM-resident Qwen3.8-125B NVFP4, 63.3\,GiB routed-expert footprint).
Moving from plain AR ($T{=}1$, $5.09\text{ ms/win}$, $10$ experts/layer) to unpruned speculation inflates mean distinct experts per layer to $26.53$ at $T_{\max}{=}4$ ($\bar{T}{=}3.70$, $7.21\text{ ms}$), $34.80$ at $T_{\max}{=}8$ ($\bar{T}{=}5.47$, $8.72\text{ ms}$), $37.18$ at $T_{\max}{=}12$ ($\bar{T}{=}6.06$, $9.73\text{ ms}$), and $37.50$ at $T_{\max}{=}16$ ($\bar{T}{=}6.17$, $9.79\text{ ms}$, $+92.3\%$ verify latency vs.\ $T{=}1$).
On high-acceptance code windows (HumanEval, $\bar{T}{=}7.41$), $|U_l(T)|$ reaches $46.0$ experts/layer ($60+$ on Layer 0).
Per-layer profiling (Figure~\ref{fig:wall}b) reveals higher routing dispersion in boundary layers ($l{\in}\{0,1,46,47\}$) and Qwen Sparse Attention (QSA)-adjacent layers ($l{\in}\{12,18,22,28,34,38\}$) than in interior Gated DeltaNet (GDN) layers.
Because verify latency rises faster than accepted tokens beyond $T_{\max}{=}8$, unpruned profiled decode throughput peaks at $T_{\max}{=}8$ ($460.9\text{ tok/s}$) and drops to $437.4$--$438.2\text{ tok/s}$ at $T_{\max}{\in}\{12,16\}$ (Figure~\ref{fig:wall}c).

\section{\texttt{CoPrune}: Window-Aware Core-Anchored Expert Pruning}
\label{sec:prune}

To reduce routed-expert weight fetches during verification without modifying stored model weights, we formulate verification-window expert selection directly over each layer's routing weights.

\subsection{Formulation and Routing-Weight Optimality}
Fix an interior MoE layer $l \in [h,\, L - t_{\mathrm{tail}})$ (with $h$ leading and $t_{\mathrm{tail}}$ trailing boundary layers protected) and a verification window of $T$ tokens. Token $t \in \{0,\dots,T{-}1\}$ selects top-$k$ pairs $\{(e_{t,j}, w_{t,j})\}_{j=0}^{k-1}$ with non-negative weights $w_{t,j} \ge 0$, positive total weight $S_t = \sum_{j=0}^{k-1} w_{t,j} > 0$, normalized weight $\wnorm(t,j) = w_{t,j} / S_t$, and descending intra-token rank $r(t,j) \in \{0,\dots,k{-}1\}$ (with deterministic tie-breaking by slot index).

\begin{enumerate}[leftmargin=1.3em, itemsep=2pt]
  \item \textbf{Per-Token Core Floor ($\kmin$):} Each token unconditionally preserves its top-$\kmin$ original routed slots $\calC_t = \{j : r(t,j) < \kmin\}$ (with $\sum_{j \in \calC_t} w_{t,j} > 0$ guaranteed for $\kmin \ge 1$ since $S_t > 0$ and $r(t,j)$ orders weights descending). Define the \emph{window core union}
  \begin{equation}
    \calE_{\mathrm{core}} = \bigcup_{t=0}^{T-1} \{e_{t,j} : j \in \calC_t\}.
  \end{equation}
  \item \textbf{Aggregate Window Utility:} For every expert $e \in U(T)$, define its aggregate normalized routing utility
  \begin{equation}
    U(e) = \sum_{t=0}^{T-1} \sum_{j:\, e_{t,j}=e} \wnorm(t, j).
    \label{eq:win_util}
  \end{equation}
  \item \textbf{\texttt{CoPrune} Admission Rule:} Entry $(t,j)$ with expert $e = e_{t,j}$ is admitted ($m_{t,j}=1$) if and only if
  \begin{equation}
    m_{t,j} = \mathbb{I}\Big[\, r(t,j) < \kmin \;\lor\; e \in \calE_{\mathrm{core}} \;\lor\; U(e) \ge \wmin \,\Big].
    \label{eq:coprune_rule}
  \end{equation}
  \item \textbf{Routing-Weight Renormalization:} Let $K_t = \{j : m_{t,j}=1\}$ with positive retained weight $\sum_{i \in K_t} w_{t,i} > 0$. Kept weights are rescaled to preserve each token's weight sum $S_t$:
  \begin{equation}
    \hat{w}_{t,j} =
    \begin{cases}
      w_{t,j} \cdot \dfrac{S_t}{\sum_{i \in K_t} w_{t,i}}, & j \in K_t, \\
      0, & j \notin K_t.
    \end{cases}
    \label{eq:l1_renorm}
  \end{equation}
\end{enumerate}

\begin{theorem}[Routing-Weight Optimality, Core Reuse, and Perturbation Bound]
\label{thm:coprune}
Suppose $w_{t,j} \ge 0$, $S_t > 0$, $\sum_{i \in K_t} w_{t,i} > 0$ for every $t \in \{0,\dots,T{-}1\}$, and each distinct loaded expert incurs equal weight-fetch cost $B_{\mathrm{exp}}$:
\begin{enumerate}[label=(\alph*), leftmargin=1.5em, itemsep=2pt]
  \item \textbf{Zero Marginal Weight-Fetch Cost for Core-Anchored Free Reuse:} Any admission policy satisfying the core floor $\calC_t \subseteq K_t$ ($\forall t$) must load all $e \in \calE_{\mathrm{core}}$. Admitting every non-core entry $(t,j)$ with $e_{t,j} \in \calE_{\mathrm{core}}$ incurs zero marginal expert-weight fetch cost ($\Delta\mathrm{weight\text{-}fetch} = 0$, with compute and activation movement accounted separately) while increasing retained normalized routing mass by $\wnorm(t,j) \ge 0$.
  \item \textbf{Optimality Under the Routing-Weight Objective:} Let $\calE_{\mathrm{tail}} = U(T) \setminus \calE_{\mathrm{core}}$. Given the mandatory core union $\calE_{\mathrm{core}}$ and equal expert weight-fetch costs, \texttt{CoPrune} maximizes retained normalized routing mass minus a per-expert penalty $\wmin > 0$:
  \begin{equation}
    \max_{S \subseteq \calE_{\mathrm{tail}}} \sum_{e \in S} U(e) - \wmin |S|
  \end{equation}
  is attained by $S^* = \{e \in \calE_{\mathrm{tail}} : U(e) \ge \wmin\}$. Under a hard residual budget of $M \in \{0,\dots,|\calE_{\mathrm{tail}}|\}$ experts (taking $\emptyset$ for $M{=}0$), selecting the $M$ highest-utility residual experts with deterministic tie-breaking solves the constrained problem $\max_{|S| \le M} \sum_{e \in \calE_{\mathrm{core}} \cup S} U(e)$.
  \item \textbf{Weight-Sum Preservation \& $L_2$ Perturbation Bound:} Let $y_t = \sum_{j=0}^{k-1} w_{t,j} f_{e_{t,j}}(x_t)$, $\hat{y}_t = \sum_{j \in K_t} \hat{w}_{t,j} f_{e_{t,j}}(x_t)$, and $\epsilon_t = \sum_{j \notin K_t} \wnorm(t,j) \in [0,1)$. Renormalization preserves the sum of each token's routing weights ($\sum_{j \in K_t} \hat{w}_{t,j} = S_t$). If $\epsilon_t = 0$, then $\hat{y}_t = y_t$ identically; if $\epsilon_t > 0$, then
  \begin{equation}
  \begin{aligned}
    \|\hat{y}_t - y_t\|_2 &= S_t \epsilon_t \|\mu_{\mathrm{kept},t} - \mu_{\mathrm{drop},t}\|_2 \\
    &\le 2 S_t \epsilon_t \max_{0 \le j < k} \|f_{e_{t,j}}(x_t)\|_2,
  \end{aligned}
    \label{eq:l2_bound}
  \end{equation}
  where $\mu_{\mathrm{kept},t} = \hat{y}_t / S_t$ and $\mu_{\mathrm{drop},t} = \epsilon_t^{-1}\sum_{j \notin K_t} \wnorm(t,j) f_{e_{t,j}}(x_t)$ are convex combinations of expert outputs.
\end{enumerate}
\end{theorem}

\begin{proof}
\emph{(a)} Every $e \in \calE_{\mathrm{core}}$ is fetched once by grouped execution. Appending a non-core token occurrence $(t,j)$ with $e_{t,j} \in \calE_{\mathrm{core}}$ does not increase $|U_{\mathrm{kept}}(T)|$, adding $0$ bytes of expert-weight reads and $\wnorm(t,j) \ge 0$ routing mass.
\emph{(b)} Once $e \in \calE_{\mathrm{tail}}$ is loaded, admitting all its window occurrences yields utility $U(e)$ for one expert fetch. Hence $\sum_{e \in S} (U(e) - \wmin)$ separates across $e \in \calE_{\mathrm{tail}}$ and is maximized by $S^* = \{e : U(e) \ge \wmin\}$. Under a cardinality constraint $|S| \le M$, non-negativity of $U(e)$ and equal unit costs imply that selecting the top-$M$ residual experts by descending $U(e)$ with deterministic tie-breaking (and $\emptyset$ for $M{=}0$) is globally optimal for the routing-weight objective.
\emph{(c)} By Eq.~\eqref{eq:l1_renorm}, $\sum_{j \in K_t} \hat{w}_{t,j} = S_t$. When $\epsilon_t = 0$, $K_t$ retains all positive-weight slots so $\hat{w}_{t,j} = w_{t,j}$ and $\hat{y}_t = y_t$. When $\epsilon_t > 0$, $y_t/S_t = (1-\epsilon_t)\mu_{\mathrm{kept},t} + \epsilon_t\mu_{\mathrm{drop},t}$ while $\hat{y}_t/S_t = \mu_{\mathrm{kept},t}$, giving $\hat{y}_t - y_t = S_t\epsilon_t(\mu_{\mathrm{kept},t} - \mu_{\mathrm{drop},t})$, and the triangle inequality yields Eq.~\eqref{eq:l2_bound}.
\end{proof}

\subsection{Generalized Utility and Heterogeneous Fetch Cost (\texttt{CoPrune+})}
In speculative verification, earlier positions in the draft window survive with higher probability than later speculative slots; moreover, under partial-VRAM expert caching, VRAM-resident experts incur negligible marginal cost compared to PCIe-offloaded experts.

\begin{corollary}[Generalized Window Utility and Heterogeneous Fetch Cost---\texttt{CoPrune+}]
\label{cor:coprune_plus}
Assign each window position $t \in \{0,\dots,T{-}1\}$ a survival discount $\lambda_t \in (0,1]$ (e.g., $\lambda_t = \lambda^t$), a position- and layer-dependent core floor $k_{\min}^{(l)}(t) \in [1,k]$ (giving exact anchor preservation $k_{\min}^{(l)}(0){=}k$, decaying draft floors $k_{\min}^{(l)}(t) \ge k_{\mathrm{tail}}$, and $+1$ core boost on periodic attention-adjacent layers), a window-length-normalized penalty $\wmin(T) = \wmin \cdot \bigl(\sum_{t<T}\lambda_t\bigr) / \bigl(\sum_{t<T_{\mathrm{ref}}}\lambda_t\bigr)$, and each expert $e$ a non-negative marginal fetch cost $c(e) \ge 0$. Defining discounted utility $U_\lambda(e) = \sum_{t=0}^{T-1}\sum_{j:\, e_{t,j}=e} \lambda_t \wnorm(t,j)$ and generalized core union $\calE_{\mathrm{core}} = \bigcup_t \{e_{t,j} : r(t,j) < k_{\min}^{(l)}(t)\}$, the separable Lagrangian
\begin{equation}
  \max_{S \subseteq \calE_{\mathrm{tail}}} \sum_{e \in S} \Bigl(U_\lambda(e) - \wmin(T)\, c(e)\Bigr)
  \label{eq:coprune_plus}
\end{equation}
is maximized by $S^* = \{e \in \calE_{\mathrm{tail}} : U_\lambda(e) \ge \wmin(T)\, c(e)\}$, while preserving Theorem~\ref{thm:coprune}(a,c). Setting $c(e){=}c_{\mathrm{res}} \in [0,1]$ for VRAM-resident experts and $c(e){=}1$ for PCIe-offloaded experts yields \textbf{\texttt{CoPrune-Cost}} ($c_{\mathrm{res}}{=}0$ admits all resident experts at zero PCIe cost and prunes only low-utility PCIe misses). Replacing $t$ with per-stream relative position $(t - t_{\mathrm{anchor}}(b))$ across $B$ concurrent streams yields \textbf{\texttt{Batch-CoPrune+}}. Setting $\lambda_t{=}1$, $k_{\min}^{(l)}(t){=}\kmin$, $c(e){=}1$, and $B{=}1$ recovers Theorem~\ref{thm:coprune} identically.
\end{corollary}

\paragraph{Verifier Semantics, Non-Causality, and Relation to MoE-Spec.}
\texttt{LuckySpec-Prune} accepts draft tokens only when they match the pruned window verifier's picks. Because Eq.~\eqref{eq:coprune_rule} aggregates routing weights across the verification window, an earlier verifier pick can depend on later draft tokens; consequently, \texttt{LuckySpec-Prune} is an approximate verifier rather than an unpruned-equivalent exact verifier, and we use unpruned autoregressive decoding as our empirical reference throughout Section~\ref{sec:eval}.
MoE-Spec~\cite{moespec2026} caps each layer to a global expert budget $B$ and (in \S 3.3) includes \emph{shortlist substitution}, replacing dropped experts from within the selected budget so every token still executes $k$ experts when $B \ge k$. In contrast, \texttt{CoPrune} protects each token's original routed top-$\kmin$ experts without substituting unrouted experts, protects boundary layers, and adapts expert counts dynamically to window size $T$ via $\wmin$. Our empirical comparisons evaluate the global top-$B$ \emph{truncation} variant of MoE-Spec (without shortlist substitution), scoping token-starvation observations strictly to that truncation configuration.
Both \texttt{CoPrune} and \texttt{CoPrune+} execute inside a single 256-thread GPU shared-memory planner ($<3\,\mu\text{s}$ per layer, zero host synchronization) paired with zero-weight-skipping combine kernels; full SM120 and SM89 kernel co-design details are provided in Appendix~\ref{app:kernels}.

\section{\texttt{DriftGuard}: Protected-Vocabulary and Bounded-Ledger Verification}
\label{sec:driftguard}

\subsection{Motivation: Unshielded Target-Distribution Relaxation}
Training-free relaxed verifiers such as FSD~\cite{holsman2025fuzzy} and JuDi~\cite{sun2026judi} accept mismatched draft tokens when draft-vs-target distributional divergence falls below a threshold.
Even when single-step divergence or target probability deficit is small, however, substituting a semantically sensitive token (e.g., swapping digits \texttt{18} and \texttt{12} when $p_t(\texttt{18}){=}0.52, p_t(\texttt{12}){=}0.40$, clipped log-probability deficit $0.26\text{ nats}$) can derail multi-step mathematical or code trajectories.
In our controlled 125B evaluation (Section~\ref{sec:eval}, Figure~\ref{fig:dg_anatomy}), unshielded single-step target-distribution proxy rules paired with \texttt{CoPrune} relax up to $9.94\%$ of tokens, dropping accuracy on our 100-item MATH-500 Level 4--5 stress test (4,096-token generation cap) from $88/100$ down to $80/100$ (with peak ledger $7.66$) and reducing HumanEval-164 pass@1 to $90.85\%$.

\subsection{Five-Gate Architecture and Formal Bounds}
\texttt{DriftGuard} evaluates each draft token $d_t$ against the verifier's pick $y_t$ sequentially through five training-free gates (Algorithm~\ref{alg:driftguard}):
\begin{itemize}[leftmargin=1.3em, itemsep=2pt]
  \item \textbf{Gate 1 (Bidirectional Red-Zone Mask):} A deterministic offline mask $\calR \subset \calV$ (built once in $<20\text{ ms}$) covers ASCII digits, math/logic/comparison/code operators, Python multi-space indentation ($\ge 2$ spaces), listed control and negation keywords (\texttt{not}, \texttt{if}, \texttt{return}, \dots), listed CJK fullwidth digits and negation/numeral codepoints (\texttt{U+4E0D}, \texttt{U+6CA1}, \texttt{U+975E}, \texttt{U+96F6}--\texttt{U+4EBF}), EOS/special tokens, and active tool-call spans. On Qwen3.8-125B, $|\calR| = 16{,}410 / 248{,}320$ ($6.6\%$). Relaxation is blocked whenever $d_t \in \calR \lor y_t \in \calR$.
  \item \textbf{Gate 2 (Target Sharpness Guard):} Block if $p_t(y_t) \ge \tau_{\mathrm{sharp}}$.
  \item \textbf{Gate 3 (Support Rank \& Ratio Floor):} Require $\mathrm{rank}_t(d_t) \le R_{\max}$ and $p_t(d_t) \ge \max(p_{\min}, \alpha\, p_t(y_t))$.
  \item \textbf{Gate 4 (Anchor Spacing):} Cap consecutive relaxed tokens at $m_{\mathrm{consec}}$ (blocking relaxation when $c_{t-1} \ge m_{\mathrm{consec}}$); every exact match or window-end bonus token resets $c_t \leftarrow 0$.
  \item \textbf{Gate 5 ($O(1)$ Leaky-Integrator Deficit Ledger):} Track a single scalar $L_t \ge 0$ with decay $\gamma \in (0,1)$ and stepwise \emph{clipped log-probability deficit} $s_t = \max\!\big(0, \ln \frac{p_t(y_t)}{p_t(d_t)}\big)$. Relax only if $\gamma L_{t-1} + s_t \le \Dmax$.
\end{itemize}

\begin{algorithm}[t]
\caption{DriftGuard Window Verification}
\label{alg:driftguard}
\begin{algorithmic}[1]
\Require Drafts $d_{0:T-2}$, verifier picks $y_{0:T-1}$, Red-Zone $\calR$, state $(L, c)$
\State $a \leftarrow 0$
\While{$a < T - 1$}
  \If{$d_a = y_a$}
    \State $c \leftarrow 0;\; L \leftarrow \gamma L$ \Comment{Exact match: hard anchor}
  \Else
    \State \textbf{if} $\mathrm{tool} \lor d_a {\in} \calR \lor y_a {\in} \calR$ \textbf{then break} \Comment{Gate 1}
    \State $(p_d, p_y, r_d) \leftarrow \mathrm{ProbeGPU}(a)$ \Comment{On mismatch}
    \State \textbf{if} $p_y \ge \tau_{\mathrm{sharp}}$ \textbf{then break} \Comment{Gate 2}
    \State \textbf{if} $r_d{>}R_{\max} \lor p_d{<}\max(p_{\min},\alpha p_y)$ \textbf{then break} \Comment{Gate 3}
    \State \textbf{if} $c \ge m_{\mathrm{consec}}$ \textbf{then break} \Comment{Gate 4}
    \State $s \leftarrow \max(0, \ln(p_y / p_d));\; L' \leftarrow \gamma L + s$
    \State \textbf{if} $L' > \Dmax$ \textbf{then break} \Comment{Gate 5}
    \State $y_a \leftarrow d_a;\; L \leftarrow L';\; c \leftarrow c + 1$
  \EndIf
  \State $a \leftarrow a + 1$
\EndWhile
\State $c \leftarrow 0;\; L \leftarrow \gamma L$ \Comment{Bonus token $y_a$ is always verifier's pick}
\State \Return $(a,\; y_{0:a})$
\end{algorithmic}
\end{algorithm}

\begin{proposition}[Local Agreement on Protected Vocabulary]
\label{prop:redzone}
Under Gate 1 ($d_t \notin \calR \land y_t \notin \calR$ on every relaxed step), conditional on the current generated prefix $\hat{x}_{<t}$, the Red-Zone shield enforces token-level agreement with the verifier's pick ($\hat{x}_t = y_t$) whenever either candidate ($d_t$ or $y_t$) belongs to the protected vocabulary $\calR$ defined by the listed categories above.
\end{proposition}

\begin{theorem}[$O(1)$ Clipped Log-Probability Deficit Ledger Bounds]
\label{thm:ledger}
Let $L_0 = 0$, $s_t = \mathbb{I}[\hat{x}_t \neq y_t]\max\!\big(0, \ln\frac{p_t(y_t)}{p_t(\hat{x}_t)}\big)$ be the stepwise clipped log-probability deficit, and $L_t = \gamma L_{t-1} + s_t$ with $\gamma \in (0,1)$. Under Algorithm~\ref{alg:driftguard}, for every generation horizon $N \ge 1$:
\begin{enumerate}[label=(\alph*), leftmargin=1.5em, itemsep=2pt]
  \item \textbf{Stepwise Deficit Cap:} Every relaxed token satisfies $s_t \le s_{\max} := \min\!\big(\ln \alpha^{-1},\, \ln(\tau_{\mathrm{sharp}}/p_{\min})\big)$.
  \item \textbf{Discounted Sum \& Sliding-Window Bound:} $L_t = \sum_{i=1}^t \gamma^{t-i} s_i \le \Dmax$ for all $t \ge 1$ in $O(1)$ state. Over any contiguous $W$-token window ending at~$t$,
  \begin{equation}
    \sum_{i=t-W+1}^{t} s_i \le \gamma^{-(W-1)} \Dmax.
    \label{eq:burst_bound}
  \end{equation}
  \item \textbf{Amortized Asymptotic Deficit Rate:} Summing $s_t = L_t - \gamma L_{t-1}$ from $t{=}1$ to $N$ yields
  \begin{equation}
  \begin{aligned}
    \frac{1}{N}\sum_{t=1}^{N} s_t &= \frac{L_N + (1-\gamma)\sum_{t=1}^{N-1} L_t}{N} \\
    &\le (1 - \gamma) \Dmax + \frac{\gamma \Dmax}{N}.
  \end{aligned}
    \label{eq:asymp_rate}
  \end{equation}
\end{enumerate}
\end{theorem}

\begin{proof}
\emph{(a)} Gate 2 gives $p_t(y_t) < \tau_{\mathrm{sharp}}$ and Gate 3 gives $p_t(\hat{x}_t) \ge \max(p_{\min}, \alpha p_t(y_t))$, bounding $\ln(p_t(y_t)/p_t(\hat{x}_t))$.
\emph{(b)} $L_t \le \Dmax$ holds by induction since $L_0{=}0 \le \Dmax$, exact/bonus steps multiply by $\gamma < 1$, and Gate 5 rejects any relaxation with $\gamma L_{t-1} + s_t > \Dmax$. Since $\gamma^{t-i} \ge \gamma^{W-1}$ for $i \in [t-W+1, t]$ and $s_i \ge 0$, $\gamma^{W-1}\sum_{i=t-W+1}^t s_i \le L_t \le \Dmax$, giving Eq.~\eqref{eq:burst_bound}.
\emph{(c)} Telescoping $\sum_{t=1}^N (L_t - \gamma L_{t-1}) = L_N + (1-\gamma)\sum_{t=1}^{N-1} L_t$ with $L_0=0$ and $0 \le L_t \le \Dmax$ yields Eq.~\eqref{eq:asymp_rate}.
\end{proof}

\noindent The ledger bounds the discounted sum and amortized rate of clipped log-probability deficits along the generated trajectory, while Gate 1 enforces local agreement on $\calR$. Because $\sim 80\%$ of draft rows match the verifier pick ($d_t = y_t$), our match-skipping GPU probe avoids full-vocabulary logit scans on exact matches. Our extended verifier (\textbf{\texttt{DriftGuard+}}) further adds a Red-Zone-first 16-byte single-CTA GPU probe (replacing 1\,MiB host logits readback), an arithmetic quantifier and equation-span context shield, and zero-extra-forward \textbf{Pivot Truncation (\texttt{PivotTrunc})}, which truncates a pruned bonus row whose top-1/top-2 logit margin satisfies $\Delta_{12} < \tau_{\mathrm{piv}}$ on a protected token so the next round recomputes it as an unpruned anchor (Appendix~\ref{app:kernels}).

\section{Experimental Evaluation}
\label{sec:eval}

\subsection{Experimental Setup}
\textbf{Hardware, Engines, and Models.}
Experiments span two GPU architectures and four execution environments:
(i)~\textbf{Basalt}~\cite{basalt2026} (NVFP4 weights, 100\% VRAM-resident, INT8 KV cache, native MTP drafting with $s{=}8$) on a single NVIDIA RTX PRO 6000 Blackwell Server Edition (96\,GiB GDDR7, SM120), evaluating \textbf{Qwen3.8-125B} (\texttt{Qwen/Qwen3.8-Flash-Next}, $L{=}48, E{=}512$, top-$10{+}1$ shared, hybrid 36 GDN + 12 QSA, $V{=}248\mathrm{K}$), \textbf{Qwen3.8-35B-A3B} (community checkpoint \texttt{empero-ai/Qwen3.8-35B-A3B-Distill} on the Qwen3.6-35B-A3B topology), and \textbf{Qwen3.6-35B-A3B} (\texttt{Qwen/Qwen3.6-35B-A3B}, $L{=}40, E{=}256$, top-$8{+}1$ shared, including stacking with a distilled Q4 MTP drafter \texttt{LLR-MTP}~\cite{li2026echoroute}, a Qwen3.5-35B DFlash drafter~\cite{zlab2025dflash} at $s{=}16$, and Lossless Logit Regrafting \texttt{LLR} draft-tree verification);
(ii)~\textbf{Strata}~\cite{strata2026} (CUDA-Graph 4-bit inference engine) on a single NVIDIA L4 (24\,GiB GDDR6, 300\,GB/s, SM89), evaluating \textbf{Qwen4-35B-A3B} (\texttt{Qwen/Qwen4-35B-A3B}, \texttt{UD-Q4\_K\_M}, $L{=}40, E{=}256$, top-$8{+}1$ shared, 11.52\,GiB host-cached Engram embedding shard) across native MTP, distilled \texttt{LLR-MTP-32K}, causal \texttt{EchoRoute}, partial-VRAM expert-cache offload, and small-batch concurrent serving (detailed in Appendix~\ref{app:l4});
(iii)~native \textbf{PyTorch/Transformers} (BF16, SM120) on \textbf{Qwen3.5-35B-A3B} (\texttt{Qwen/Qwen3.5-35B-A3B}, $256\mathrm{E}$) and \textbf{Qwen3-30B-A3B} (\texttt{Qwen/Qwen3-30B-A3B}~\cite{yang2025qwen3}, $128\mathrm{E}$) for router telemetry and isolated GPU MoE FFN microbenchmarks; and
(iv)~unmodified \textbf{vLLM 0.34.0}~\cite{kwon2023vllm} (BF16, SM120) on Qwen3-30B-A3B for an unpruned N-gram speculation control ($T{=}6$, prompt lookup 4).

\textbf{Benchmarks, Modes, and Baselines.}
We evaluate Full GSM8K ($1{,}319$ items)~\cite{cobbe2021gsm8k}, Full HumanEval ($164$ items, isolated Python subprocess pass@1)~\cite{chen2021humaneval}, Full MATH-500 ($500$ items)~\cite{hendrycks2021math}, a 100-item Level 4--5 subset of MATH-500 evaluated with thinking enabled up to $4{,}096$ tokens (\texttt{MATH-Hard-4K}; $2{,}083$ graded 125B evaluations total), and a 14-prompt English and Chinese technical suite (\texttt{Bilingual-14}); L4 evaluations cover Bilingual-14, Full HumanEval-164, GSM8K-100, and MATH-100 ($364$ graded items). Unless noted, Basalt and Strata numbers report engine decode throughput (\texttt{tok/s}); end-to-end wall throughput is also reported.
We test two operating modes---\textbf{\texttt{LuckySpec-Prune}} (\texttt{CoPrune} only) and \textbf{\texttt{LuckySpec-Full}} (\texttt{CoPrune}+\texttt{DriftGuard} at $\Dmax{\in}\{3.0, 5.5\}$)---against four baselines: (1)~Plain AR ($T{=}1$) and Unpruned Speculation ($s{=}8$); (2)~\textbf{\texttt{MoE-Spec (trunc., $B$)}}~\cite{moespec2026}, the global top-$B$ expert-count truncation variant without shortlist substitution; (3)~\textbf{\texttt{Target log-ratio (unsh.)}}, an unshielded single-step target log-ratio proxy ($\ln(p_t(y_t)/p_t(d_t)) \le 2.0$, special/EOS tokens only) paired with \texttt{CoPrune}; and (4)~\textbf{\texttt{Target prob.-floor/ratio (unsh.)}}, an unshielded single-step target probability-floor/ratio proxy ($p_t(d_t) \ge 0.01$ and $p_t(d_t) \ge 0.04\,p_t(y_t)$) paired with \texttt{CoPrune}. Because these two proxy baselines operate on single-step target probabilities alongside \texttt{CoPrune}, they are distinct from the original draft-vs-target divergence implementations of JuDi~\cite{sun2026judi} and FSD~\cite{holsman2025fuzzy}.
Complete hyperparameters are listed in Appendix~\ref{app:configs} (Table~\ref{tab:configs}). Code, CUDA patches, evaluation scripts, and archived benchmark records are publicly released at \url{https://github.com/larryllr/LuckySpec} (archived at DOI \texttt{10.5281/zenodo.25074813}).

\subsection{Main Results on Single-GPU Qwen3.8-125B}
\label{sec:main_125b}
Table~\ref{tab:main_125b} and Figure~\ref{fig:pareto} report single-load hot-switched Blackwell SM120 results ($T{=}0.0$, profiler off) across all $2{,}083$ graded evaluations and Bilingual-14.

On Qwen3.8-125B, \textbf{\texttt{LuckySpec-Prune}} improves decode throughput over unpruned speculative decoding by \textbf{19.3\%} on GSM8K ($488.9 \to 583.4\text{ tok/s}$), \textbf{20.1\%} on HumanEval ($549.4 \to 659.6\text{ tok/s}$), \textbf{18.7\%} on MATH-500 ($493.4 \to 585.7\text{ tok/s}$), and \textbf{19.3\%} on Bilingual-14 ($467.4 \to 557.9\text{ tok/s}$). End-to-end wall throughput rises correspondingly by $+16.6\%$ on GSM8K ($424.6 \to 495.2$), $+13.8\%$ on HumanEval ($400.3 \to 455.5$), $+17.9\%$ on MATH-500 ($465.8 \to 549.1$), and $+19.5\%$ on Bilingual-14 ($408.8 \to 488.5\text{ tok/s}$).
Relative to the unpruned reference ($1{,}137/1{,}319$, $152/164$, $368/500$, matching plain AR's per-item pass/fail outcomes across all $1{,}983$ problems), \texttt{LuckySpec-Prune} changes aggregate correct counts by $+1$, $+2$, and $+1$: GSM8K $1{,}137 \to 1{,}138$ ($54$ wrong$\to$right vs.\ $53$ right$\to$wrong paired flips), HumanEval $152 \to 154$ ($3/1$), and MATH-500 $368 \to 369$ ($15/14$).

\begin{table*}[t]
  \centering
  \footnotesize
  \setlength{\tabcolsep}{2.5pt}
  \caption{\textbf{Single-GPU Qwen3.8-125B (512E Top-10, NVFP4) on Blackwell RTX PRO 6000 (SM120).} Deterministic decoding ($T{=}0.0$, profiler off, decode \texttt{tok/s}) across Full HumanEval-164, Full GSM8K-1319, Full MATH-500, and the 100-item Level 4--5 MATH-500 subset at a 4,096-token cap (Hard-4K). Both target-distribution proxy baselines are unshielded and paired with \texttt{CoPrune} ($\dagger$: $\kmin{=}3, \wmin{=}0.19$; $\ddagger$: $\kmin{=}2, \wmin{=}0.22$). Peak ledger $\max L_t$ reports (full-suite / Hard-4K). Bold indicates best accuracy or speed among pruned methods.}
  \label{tab:main_125b}
  \begin{tabular}{lrrrrrrrrr}
    \toprule
    \textbf{Method} & \textbf{All-14} & \textbf{ZH-3} & \textbf{vs.\ AR} & \textbf{Ver.} & \textbf{HE-164} & \textbf{GSM8K} & \textbf{MATH} & \textbf{Hard-4K} & \textbf{$\max L_t$} \\
     & (tok/s) & (tok/s) & ($\times$) & (ms) & (\% @ tok/s) & (\% @ tok/s) & (\% @ tok/s) & (/100 @ tok/s) & (all / 4K) \\
    \midrule
    Plain AR ($T{=}1$) & 196.3 & 196.3 & $1.00\times$ & 5.09 & 92.68 @ 196 & 86.20 @ 196 & 73.60 @ 196 & -- & -- \\
    Unpruned Spec ($s{=}8$) & 467.4 & 416.4 & $2.38\times$ & 8.61 & 92.68 @ 549 & 86.20 @ 489 & 73.60 @ 493 & 88 @ 420 & -- \\
    \midrule
    MoE-Spec (trunc., $B{=}19$) & 515.7 & 452.5 & $2.63\times$ & 6.96 & 93.29 @ 698 & 84.84 @ 600 & \textbf{74.40} @ 600 & -- & -- \\
    MoE-Spec (trunc., $B{=}16$) & 540.5 & 450.8 & $2.75\times$ & 6.82 & 93.90 @ 719 & 81.80 @ 614 & 74.20 @ 613 & -- & -- \\
    Target log-ratio$^\dagger$ & 626.0 & 543.2 & $3.19\times$ & 6.84 & 92.07 @ 704 & 84.53 @ 652 & 71.80 @ 661 & 86 @ 552 & 4.27 / 3.87 \\
    Target prob.-floor$^\ddagger$ & \textbf{643.6} & \textbf{559.7} & $\mathbf{3.28\times}$ & \textbf{6.47} & 90.85 @ \textbf{730} & 84.23 @ \textbf{684} & 72.00 @ \textbf{696} & 80 @ \textbf{567} & 6.82 / 7.66 \\
    \midrule
    \texttt{LuckySpec-Prune} & 557.9 & 489.0 & $2.84\times$ & 7.11 & 93.90 @ 660 & \textbf{86.28} @ 583 & 73.80 @ 586 & \textbf{87} @ 485 & -- \\
    \texttt{LuckySpec-Full} ($\Dmax{=}3.0$) & 587.4 & 515.0 & $2.99\times$ & 6.91 & \textbf{94.51} @ 692 & 84.00 @ 634 & 72.60 @ 635 & \textbf{87} @ 541 & 3.00 / 2.99 \\
    \texttt{LuckySpec-Full} ($\Dmax{=}5.5$) & 619.2 & 547.7 & $3.15\times$ & 6.87 & 92.68 @ 712 & 84.15 @ 654 & 73.80 @ 655 & 86 @ 547 & 5.47 / 5.33 \\
    \bottomrule
  \end{tabular}
\end{table*}

\paragraph{Comparison with \texttt{MoE-Spec (trunc.)}.}
Accuracy--throughput trade-offs vary systematically across tasks and baselines. At matched expert-count budgets ($B{=}19$ near \texttt{LuckySpec-Prune}'s $18.8$ experts; $B{=}16$ near \texttt{LuckySpec-Full}'s $15.7$), \texttt{MoE-Spec (trunc.)} achieves higher accuracy and decode speed on MATH-500 ($74.4\%$ at $600\text{ tok/s}$ for $B{=}19$ vs.\ $73.8\%$ at $586\text{ tok/s}$) and faster decode on HumanEval ($698$--$719$ vs.\ $660\text{ tok/s}$), while scoring lower on Full GSM8K-1319 ($84.84\%$ at $B{=}19$ and $81.80\%$ at $B{=}16$ vs.\ $86.28\%$ for \texttt{LuckySpec-Prune}) and running slower on Bilingual-14 ($515.7$--$540.5$ vs.\ $557.9\text{ tok/s}$).

\paragraph{Relaxed Verification and 4,096-Token Stress Test.}
At $\Dmax{=}3.0$, \texttt{LuckySpec-Full} reaches $587.4\text{ tok/s}$ on Bilingual-14 ($+25.7\%$), $94.51\%$ ($155/164$) at $692\text{ tok/s}$ on HumanEval, $84.00\%$ on GSM8K, and $72.60\%$ on MATH-500; at $\Dmax{=}5.5$, it reaches $619.2\text{ tok/s}$ on Bilingual-14 ($+32.5\%$), $92.68\%$ at $712\text{ tok/s}$ on HumanEval, $84.15\%$ on GSM8K, and $73.80\%$ on MATH-500. On \texttt{MATH-Hard-4K}, the unpruned reference solves $88/100$ ($420\text{ tok/s}$), \texttt{LuckySpec-Prune} solves $87/100$ ($485\text{ tok/s}$), and \texttt{LuckySpec-Full} solves $87/100$ ($\Dmax{=}3.0$, $541\text{ tok/s}$, $\max L_t{=}2.99$) and $86/100$ ($\Dmax{=}5.5$, $547\text{ tok/s}$, $\max L_t{=}5.33$), compared to $86/100$ ($\max L_t{=}3.87$) and $80/100$ ($\max L_t{=}7.66$) for the two unshielded proxy baselines.

\subsection{Component Ablations and Interaction Analysis}
\begin{figure*}[t]
  \centering
  \includegraphics[width=\textwidth]{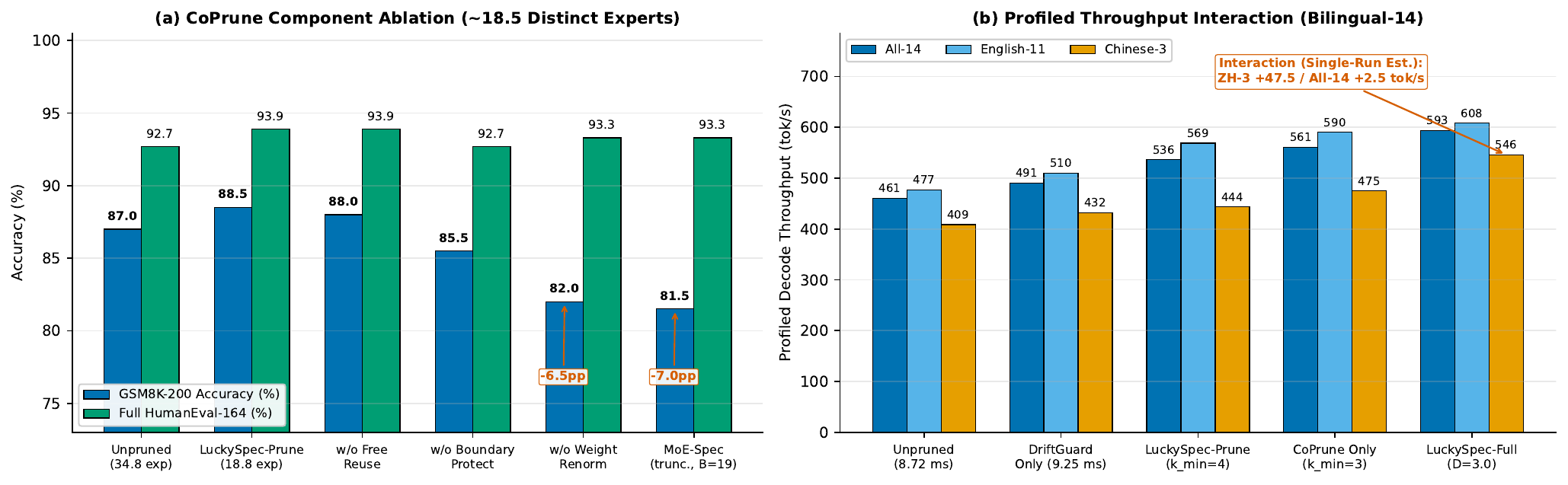}
  \caption{\textbf{Component Ablations and Throughput Interaction on Qwen3.8-125B ($T_{\max}{=}8$, Profiler Enabled).} \emph{(a)} At $\sim 18.5$ distinct experts/layer, disabling weight renormalization drops GSM8K-200 by $-6.5\text{ pp}$, removing boundary protection drops $-3.0\text{ pp}$, and \texttt{MoE-Spec (trunc., $B{=}19$)} drops $-7.0\text{ pp}$. \emph{(b)} \texttt{DriftGuard} alone increases verify latency ($8.72 \to 9.25\text{ ms/win}$); combining with \texttt{CoPrune} yields point-estimate throughput interactions of $+47.5\text{ tok/s}$ on Chinese-3 and $+2.5\text{ tok/s}$ on All-14.}
  \label{fig:synergy}
\end{figure*}

Figure~\ref{fig:synergy} and Table~\ref{tab:ablation} report controlled 48-layer profiling ablations ($T_{\max}{=}8$, per-layer profiling enabled; instrumentation slightly lowers raw decode throughput relative to profiler-off runs in Table~\ref{tab:main_125b}) across Bilingual-14, GSM8K-200, and Full HumanEval-164.

\paragraph{Weight Renormalization and Boundary Protection.}
Removing weight rescaling (Theorem~\ref{thm:coprune}c) leaves distinct experts nearly unchanged ($18.2$ vs.\ $18.8$) but drops GSM8K-200 by $-6.5\text{ pp}$ ($88.5\% \to 82.0\%$). Pruning the first and last 2 layers trims $2.1$ additional experts ($18.8 \to 16.7$) at a $-3.0\text{ pp}$ GSM8K-200 cost ($88.5\% \to 85.5\%$). Disabling core-anchored free reuse (Theorem~\ref{thm:coprune}a) keeps the same loaded-expert count ($18.8$) while reducing retained token-expert entries ($41.2 \to 40.6$), with small point-estimate drops on GSM8K-200 ($88.5\% \to 88.0\%$) and Bilingual-14 ($536.1 \to 534.2\text{ tok/s}$).

\paragraph{Core-Floor Necessity and Truncation Coupling.}
At matched expert count ($B{=}19$, $18.3$ experts), \texttt{MoE-Spec (trunc.)} drops GSM8K-200 to $81.5\%$ ($-7.0\text{ pp}$ vs.\ \texttt{LuckySpec-Prune}). Tightening truncation to $B{\in}\{12,10\}$ drops GSM8K-200 to $73.5\% / 70.0\%$ and HumanEval to $90.9\% / 86.0\%$; lowering \texttt{CoPrune}'s core floor to $\kmin{=}1$ likewise degrades Full GSM8K-1319 to $71.8\%$ (MATH-500 $67.8\%$), confirming $\kmin \ge 2$. Pairing \texttt{MoE-Spec (trunc.)} ($B{\in}\{16,14\}$) directly with \texttt{DriftGuard} drops GSM8K-200 by $-5.0\text{ pp}$ ($83.0\% \to 78.0\%$ at $B{=}16$; $85.0\% \to 80.0\%$ at $B{=}14$).

\begin{figure*}[t]
  \centering
  \includegraphics[width=\textwidth]{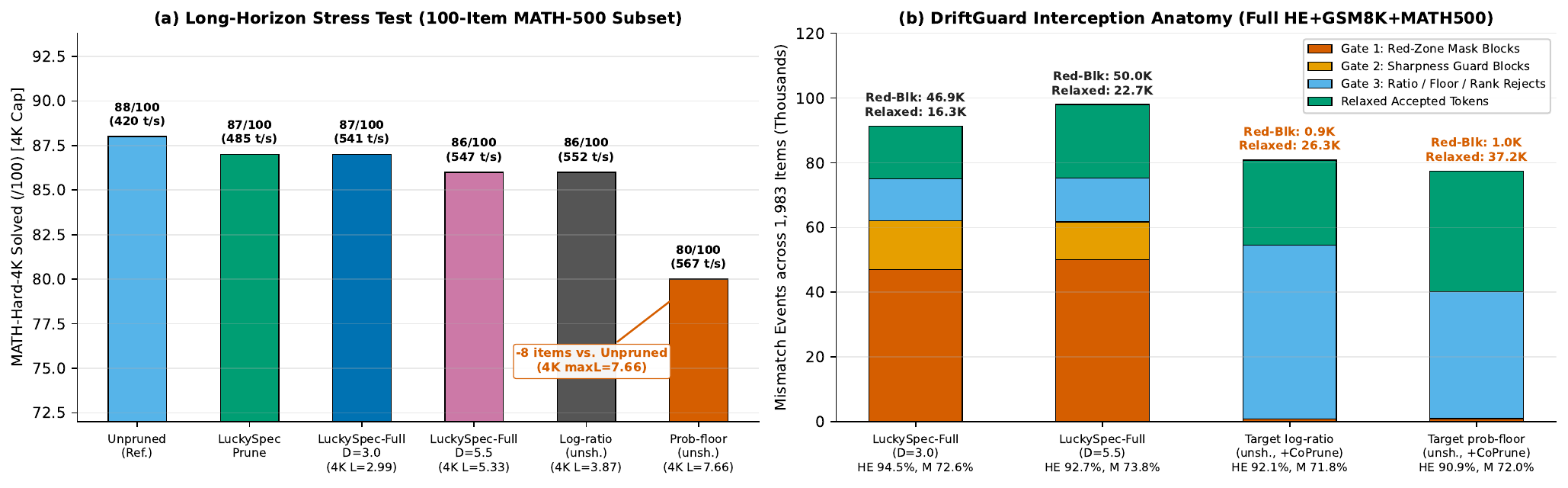}
  \caption{\textbf{Long-Horizon Stress Test and \texttt{DriftGuard} Interception Anatomy.} \emph{(a)} On the 100-item Level 4--5 MATH-500 subset at a 4,096-token cap (\texttt{MATH-Hard-4K}), \texttt{LuckySpec-Full} solves $87/100$ at $\Dmax{=}3.0$ ($541\text{ tok/s}$, $\max L_t{=}2.99$) and $86/100$ at $\Dmax{=}5.5$ ($547\text{ tok/s}$, $\max L_t{=}5.33$), vs.\ $80/100$ ($\max L_t{=}7.66$) for the unshielded target probability-floor/ratio proxy. \emph{(b)} Across all 1,983 items, Gate 1 intercepts $46.9\mathrm{K}$--$50.0\mathrm{K}$ protected-vocabulary substitutions vs.\ $<1.0\mathrm{K}$ for unshielded proxies.}
  \label{fig:dg_anatomy}
\end{figure*}

\paragraph{Component Interaction and Red-Zone Interception.}
Enabling \texttt{DriftGuard} alone expands $\bar{T}$ ($5.47 \to 6.05$), increasing distinct experts ($34.8 \to 37.6$) and verify latency ($8.72 \to 9.25\text{ ms}$), yielding single-run gains of $+30.1\text{ tok/s}$ on All-14 ($460.6 \to 490.8$) and $+23.4\text{ tok/s}$ on Chinese-3 ($408.6 \to 432.0$). \texttt{CoPrune} ($\kmin{=}3$) alone adds $+100.2\text{ tok/s}$ on All-14 ($560.8$) and $+66.4\text{ tok/s}$ on Chinese-3 ($475.0$). Combining both (\texttt{LuckySpec-Full}, $\Dmax{=}3.0$) yields $+132.8\text{ tok/s}$ on All-14 ($593.5$, positive point-estimate interaction $+2.5\text{ tok/s}$) and $+137.3\text{ tok/s}$ on Chinese-3 ($545.9$, $+47.5\text{ tok/s}$), holding the expanded window to $15.7$ experts ($7.11\text{ ms}$). Across all $1{,}983$ graded items (Figure~\ref{fig:dg_anatomy}b), Gate 1 intercepts $46{,}946$ ($\Dmax{=}3.0$) and $50{,}035$ ($\Dmax{=}5.5$) protected-vocabulary substitutions vs.\ $0.9\mathrm{K}$--$1.0\mathrm{K}$ for the unshielded proxy baselines.

\begin{table*}[t]
  \centering
  \footnotesize
  \setlength{\tabcolsep}{5.5pt}
  \caption{\textbf{Controlled Component Ablations on Qwen3.8-125B ($T_{\max}{=}8$, Profiler Enabled).} Reports 48-layer distinct experts $|U_{\mathrm{kept}}|$ (\% of pre-pruning count), profiled decode throughput, GSM8K-200, and Full HumanEval-164. Bold indicates best metric among pruned/modified configurations.}
  \label{tab:ablation}
  \begin{tabular}{lrrrrrr}
    \toprule
    \textbf{Configuration} & \textbf{All-14} & \textbf{ZH-3} & \textbf{Verify} & \textbf{$|U_{\mathrm{kept}}|$} & \textbf{GSM8K-200} & \textbf{HE-164} \\
     & (tok/s) & (tok/s) & (ms/win) & (\% raw) & (\%) & (\%) \\
    \midrule
    Unpruned Spec & 460.6 & 408.6 & 8.72 & 34.8 (100.0\%) & 87.0 & 92.7 \\
    \texttt{LuckySpec-Prune} & 536.1 & 443.6 & 7.15 & 18.8 (52.9\%) & \textbf{88.5} & 93.9 \\
    \quad w/o Free Reuse & 534.2 & 448.5 & 7.17 & 18.8 (53.0\%) & 88.0 & 93.9 \\
    \quad w/o Boundary Protection & 542.6 & 446.5 & 6.93 & 16.7 (47.5\%) & 85.5 & 92.7 \\
    \quad w/o Weight Renormalization & 537.3 & 445.3 & 7.04 & 18.2 (53.0\%) & 82.0 & 93.3 \\
    MoE-Spec (trunc., $B{=}19$) & 510.9 & 425.6 & 7.28 & 18.3 (54.1\%) & 81.5 & 93.3 \\
    \midrule
    \texttt{DriftGuard} Only & 490.8 & 432.0 & 9.25 & 37.6 (100.0\%) & 82.5 & 93.3 \\
    \texttt{CoPrune} ($\kmin{=}3$) Only & 560.8 & 475.0 & \textbf{6.70} & \textbf{14.2} (41.1\%) & 85.5 & \textbf{94.5} \\
    \texttt{LuckySpec-Full} ($\Dmax{=}3.0$) & \textbf{593.5} & \textbf{545.9} & 7.11 & 15.7 (41.6\%) & 82.0 & \textbf{94.5} \\
    \bottomrule
  \end{tabular}
\end{table*}

\subsection{Generalization Across Window Widths, Models, Engines, Drafters, and Hardware}
\label{sec:generalization}

\begin{table*}[b]
  \centering
  \footnotesize
  \setlength{\tabcolsep}{5pt}
  \caption{\textbf{Summary Across Models and Engine Roles on Blackwell SM120.} End-to-end: Basalt 125B ($1{,}983$ items; 125B rows show accuracy \%, with decode \texttt{tok/s} in Table~\ref{tab:main_125b}) and Basalt 35B (HE-164, GSM8K-500, MATH-200; decode \texttt{tok/s}); unmodified vLLM 0.34.0 control: 30B (HE-164, GSM8K-200, MATH-100; wall \texttt{tok/s}); PyTorch BF16: isolated FFN microbenchmark. Bold indicates best accuracy or speed among pruned methods in each model group. See Appendix~\ref{app:l4} for NVIDIA L4 (Strata) end-to-end results.}
  \label{tab:multimodel}
  \begin{tabular}{llrrrr}
    \toprule
    \textbf{Model (Topology)} & \textbf{Engine / Method} & \textbf{All-14} & \textbf{GSM8K} & \textbf{HE-164} & \textbf{MATH} \\
     & & (tok/s) & (\% @ tok/s) & (\% @ tok/s) & (\% @ tok/s) \\
    \midrule
    Qwen3.8-125B & Basalt Plain AR / Unpruned Spec & 196.3 / 467.4 & 86.2 / 86.2 & 92.7 / 92.7 & 73.6 / 73.6 \\
    ($512\mathrm{E}$, top-$10{+}1$) & \texttt{LuckySpec-Prune} / \texttt{Full} ($\Dmax{=}5.5$) & 557.9 / \textbf{619.2} & \textbf{86.3} / 84.2 & \textbf{93.9} / 92.7 & \textbf{73.8} / \textbf{73.8} \\
    \midrule
    Qwen3.8-35B-A3B & Basalt Plain AR ($T{=}1$) & 268.2 & 97.2 @ 272 & 90.2 @ 272 & 79.5 @ 272 \\
    ($256\mathrm{E}$, top-$8{+}1$) & Basalt Unpruned Spec ($s{=}8$) & 416.3 & 97.2 @ 436 & 90.2 @ 487 & 79.5 @ 450 \\
     & MoE-Spec (trunc., $B{=}16$) & 452.9 & 96.0 @ 488 & 87.2 @ 607 & 78.5 @ 516 \\
     & Target prob.-floor (unsh.) & \textbf{548.8} & 87.8 @ \textbf{593} & 80.5 @ \textbf{654} & 67.5 @ \textbf{626} \\
     & \texttt{LuckySpec-Prune} & 457.5 & \textbf{96.2} @ 501 & \textbf{92.1} @ 584 & \textbf{79.0} @ 522 \\
     & \texttt{LuckySpec-Full} ($\Dmax{=}3.0$) & 507.1 & 93.6 @ 542 & 88.4 @ 620 & 77.0 @ 565 \\
    \midrule
    Qwen3-30B-A3B & vLLM 0.34.0 Plain AR ($T{=}1$) & 141.0 & 96.5 @ 143 & 92.7 @ 141 & 75.0 @ 144 \\
    ($128\mathrm{E}$, top-$8$) & vLLM 0.34.0 N-gram ($T{=}6$) & 108.6 & 95.5 @ 107 & 92.7 @ 159 & 76.0 @ 116 \\
    \midrule
    PyTorch BF16 & $256\mathrm{E}$ / $128\mathrm{E}$ $|U(8)|$ & \multicolumn{4}{r}{Raw $31.6 / 27.8 \xrightarrow{\texttt{CoPrune}} 20.4 / 18.8$ ($87.5\% / 89.9\%$ mass)} \\
    (FFN Microbench) & \texttt{CoPrune} FFN Speedup & \multicolumn{4}{r}{$2.63\times$ ($256\mathrm{E}$) / $1.39\times$ ($128\mathrm{E}$) at $T{=}8$ ($0\%$ starved)} \\
    \bottomrule
  \end{tabular}
\end{table*}

\paragraph{Window-Width Scaling ($T_{\max}{\in}\{4,8,12,16\}$).}
In Figure~\ref{fig:wall}(a,c), expanding $T_{\max}$ from $4 \to 8 \to 12 \to 16$ raises unpruned distinct experts from $26.5 \to 34.8 \to 37.2 \to 37.5$ and verify latency from $7.21 \to 8.72 \to 9.73 \to 9.79\text{ ms}$, causing unpruned throughput to peak at $T_{\max}{=}8$ ($460.9\text{ tok/s}$) and drop to $437.4$--$438.2\text{ tok/s}$ at $T_{\max}{\in}\{12,16\}$. \texttt{LuckySpec-Prune} keeps $13.7$--$20.1$ experts ($51.1\%$--$53.6\%$ of each run's pre-pruning count) at $490.1$--$536.1\text{ tok/s}$, while \texttt{LuckySpec-Full} ($\Dmax{=}3.0$) keeps $10.7$--$17.3$ experts ($39.2\%$--$42.4\%$) at $521.7$--$592.2\text{ tok/s}$.

\begin{figure*}[t]
  \centering
  \includegraphics[width=\textwidth]{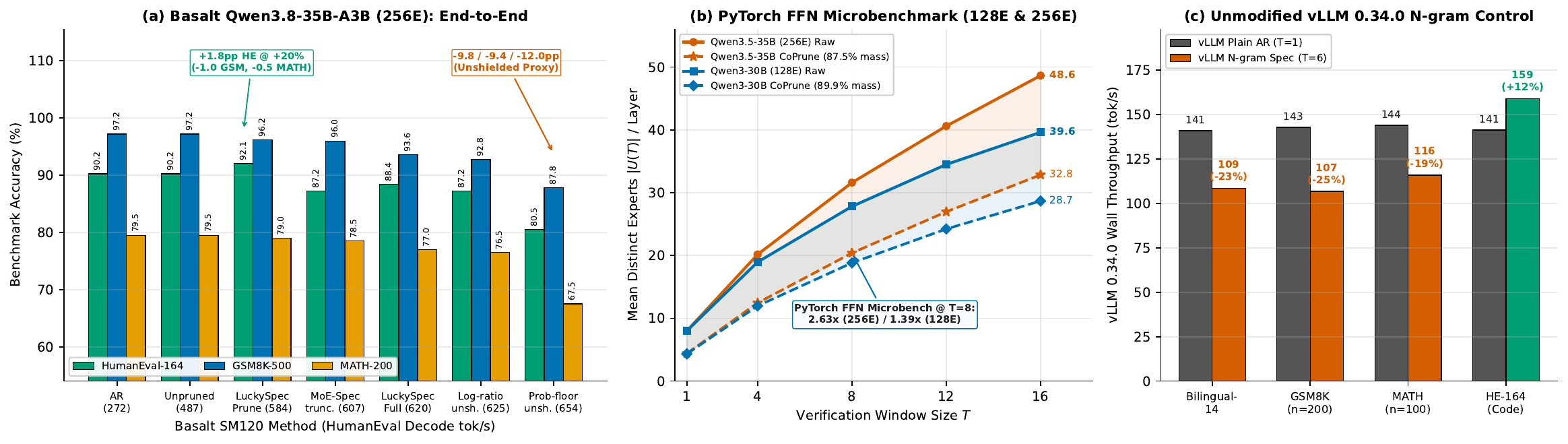}
  \caption{\textbf{Cross-Model (256E \& 128E) and Multi-Engine Studies on Blackwell SM120.} \emph{(a)} End-to-end Basalt runs on Qwen3.8-35B-A3B ($256\mathrm{E}$): \texttt{LuckySpec-Prune} improves HE-164 ($92.1\%$ vs.\ $90.2\%$) at $+20\%$ higher speed while trading $-1.0\text{ pp}$ GSM8K-500 and $-0.5\text{ pp}$ MATH-200; unshielded target proxy baselines show steeper accuracy losses. \emph{(b)} Isolated PyTorch BF16 router telemetry and CUDA-event FFN dispatch microbenchmarks ($256\mathrm{E}$ and $128\mathrm{E}$). \emph{(c)} Unmodified vLLM 0.34.0 control running unpruned N-gram speculation ($T{=}6$) on Qwen3-30B-A3B.}
  \label{fig:cross_model}
\end{figure*}

\paragraph{End-to-End Qwen3.8-35B-A3B in Basalt ($256\mathrm{E}$, 864 Graded Items).}
Figure~\ref{fig:cross_model} and Tables~\ref{tab:multimodel}--\ref{tab:stacking} evaluate generalization across $256\mathrm{E}$ and $128\mathrm{E}$ models, PyTorch microbenchmarks, unmodified vLLM 0.34.0, and stronger learned drafters. On \texttt{empero-ai/Qwen3.8-35B-A3B-Distill}, plain AR and unpruned speculation match exact scores across all suites (HE $90.24\%$, GSM8K-500 $97.20\%$, MATH-200 $79.50\%$). \texttt{LuckySpec-Prune} accelerates HumanEval-164 by $+20.0\%$ ($486.9 \to 584.0\text{ tok/s}$) at $92.07\%$ ($+1.83\text{ pp}$), while trading $-1.0\text{ pp}$ on GSM8K-500 ($96.2\%$ at $501.4\text{ tok/s}$, $+14.9\%$) and $-0.5\text{ pp}$ on MATH-200 ($79.0\%$ at $521.5\text{ tok/s}$, $+15.8\%$). \texttt{LuckySpec-Full} ($\Dmax{=}3.0$) reaches $507.1\text{ tok/s}$ Bilingual-14, $620.1$ HE ($88.41\%$), $541.6$ GSM8K ($93.60\%$), and $564.8$ MATH ($77.00\%$; $\max L_t{=}2.98$), whereas the unshielded probability-floor proxy drops to $80.49\%$ HE, $87.80\%$ GSM8K, and $67.50\%$ MATH ($\max L_t{=}6.96$).

\paragraph{PyTorch BF16 Microbenchmarks and Unmodified vLLM Control.}
Real decode windows in PyTorch BF16 across $T{\in}\{1,4,8,12,16\}$ confirm steep expert-union growth on Qwen3.5-35B-A3B ($256\mathrm{E}$: $8.0 \to 48.6$) and Qwen3-30B-A3B ($128\mathrm{E}$: $8.0 \to 39.6$). At $T{=}8$, \texttt{CoPrune} cuts distinct experts by $-35.5\%$ ($256\mathrm{E}$, $87.5\%$ mass) and $-32.3\%$ ($128\mathrm{E}$, $89.9\%$ mass) with $0\%$ starved tokens (vs.\ $2.99\%$ and $1.91\%$ for \texttt{MoE-Spec (trunc.)} at $T{=}4$), accelerating isolated MoE FFN dispatch by $2.63\times$ ($0.154 \to 0.059\text{ ms}$) on $256\mathrm{E}$ and $1.39\times$ ($0.197 \to 0.142\text{ ms}$) on $128\mathrm{E}$. In unmodified vLLM 0.34.0 on Qwen3-30B-A3B, unpruned N-gram speculation ($T{=}6$) improves wall throughput only on repetitive code (HumanEval $+12.4\%$) while slowing down $-19.4\%$ to $-25.2\%$ on Bilingual-14 ($141.0 \to 108.6$), GSM8K-200 ($142.8 \to 106.8$), and MATH-100 ($144.0 \to 116.0\text{ tok/s}$).

\paragraph{Composability with Distilled MTP, DFlash, and \texttt{LLR} Draft Trees.}
On 125B with the distilled Q4 MTP drafter \texttt{LLR-MTP} ($s{=}8$), \texttt{LuckySpec-Prune} cuts distinct experts by $47.3\%$ ($33.5 \to 17.6$) and lifts decode throughput by $+18.8\%$--$+21.2\%$ ($555.1/607.7/689.5\text{ tok/s}$ across Bilingual-14, GSM8K-200, and HE-164) at $88.5\%$ GSM8K and $93.29\%$ HE (vs.\ $87.0\%$ and $92.68\%$ unpruned); \texttt{LuckySpec-Full} reaches $635.5/681.5/715.5\text{ tok/s}$ at $\Dmax{=}5.5$, whereas \texttt{MoE-Spec (trunc., $B{=}14$) + DriftGuard} drops GSM8K-200 to $78.0\%$. On 35B with DFlash ($s{=}16$), adding \texttt{LuckySpec-Full} ($\Dmax{=}5.5$) reaches $657.0/845.0/1{,}073.5\text{ tok/s}$ with $-4.5\text{ pp}$ GSM8K-200 and $-2.44\text{ pp}$ HE-164 trade-offs; when further stacked with Lossless Logit Regrafting (\texttt{LLR}) draft-tree verification in the three-way \texttt{LLR}+DFlash+\texttt{LuckySpec-Full} configuration, throughput reaches $621.5/804.4/1{,}023.6\text{ tok/s}$ with $85.0\%$ GSM8K-200 (vs.\ $79.5\%$ for \texttt{MoE-Spec (trunc., $B{=}24$)}).

\begin{table*}[b]
  \centering
  \footnotesize
  \setlength{\tabcolsep}{5pt}
  \caption{\textbf{Composability with Distilled Q4 MTP (\texttt{LLR-MTP}, 125B) and DFlash + Lossless Logit Regrafting Tree (\texttt{LLR}, 35B) in Basalt SM120.} Evaluated on Bilingual-14 (All-14 and Chinese-3), GSM8K-200, and Full HumanEval-164 ($T{=}0.0$, decode \texttt{tok/s}). Bold indicates best accuracy or speed among pruned configurations in each model group.}
  \label{tab:stacking}
  \begin{tabular}{llrrr}
    \toprule
    \textbf{Model / Drafter} & \textbf{Verification Method} & \textbf{All-14 (ZH-3)} & \textbf{GSM8K-200} & \textbf{HE-164} \\
     & & (tok/s) & (\% @ tok/s) & (\% @ tok/s) \\
    \midrule
    Qwen3.8-125B & Unpruned (\texttt{LLR-MTP}) & 467.3 (408.7) & 87.0 @ 510.9 & 92.7 @ 568.7 \\
    (\texttt{LLR-MTP} Q4, $s{=}8$) & MoE-Spec (trunc., $B{=}14$) + \texttt{DriftGuard} & 599.7 (509.2) & 78.0 @ 670.4 & 92.7 @ \textbf{737.3} \\
     & + \texttt{LuckySpec-Prune} & 555.1 (472.9) & \textbf{88.5} @ 607.7 & 93.3 @ 689.5 \\
     & + \texttt{LuckySpec-Full} ($\Dmax{=}3.0$) & 607.8 (519.3) & 86.0 @ 660.0 & \textbf{94.5} @ 705.2 \\
     & + \texttt{LuckySpec-Full} ($\Dmax{=}5.5$) & \textbf{635.5} (\textbf{566.6}) & 84.5 @ \textbf{681.5} & 92.7 @ 715.5 \\
    \midrule
    Qwen3.6-35B-A3B & Native MTP-8 Unpruned & 560.6 (371.6) & 84.5 @ 677.0 & 90.9 @ 788.1 \\
    (DFlash $s{=}16$ \& \texttt{LLR} Tree) & DFlash Unpruned & 639.4 (442.3) & 84.5 @ 763.0 & 90.9 @ 991.5 \\
     & DFlash + \texttt{LuckySpec-Full} ($\Dmax{=}5.5$) & \textbf{657.0} (\textbf{514.8}) & 80.0 @ \textbf{845.0} & 88.4 @ \textbf{1073.5} \\
     & \texttt{LLR} + DFlash Unpruned & 612.3 (407.1) & 84.5 @ 743.0 & 90.9 @ 992.8 \\
     & \texttt{LLR} + DFlash + MoE-Spec (trunc., $B{=}24$) & 599.3 (421.7) & 79.5 @ 760.6 & \textbf{89.6} @ 980.1 \\
     & \texttt{LLR} + DFlash + \texttt{LuckySpec-Full} & 621.5 (435.9) & \textbf{85.0} @ 804.4 & 87.2 @ 1023.6 \\
    \bottomrule
  \end{tabular}
\end{table*}

\paragraph{Low-Bandwidth GPU, Partial-VRAM Offload, and Small-Batch Serving (NVIDIA L4, Strata).}
\label{sec:l4_summary}
Appendix~\ref{app:l4} (Tables~\ref{tab:l4_qwen4}--\ref{tab:l4_ext_serve} and Figures~\ref{fig:l4_strata}--\ref{fig:l4_ext}) evaluates Qwen4-35B-A3B ($256\mathrm{E}$) on a 24\,GiB NVIDIA L4 (300\,GB/s) in Strata, confirming three deployment properties beyond high-bandwidth Blackwell GDDR7:
(1)~paired with a lightweight distilled 32K-vocab MTP drafter ($N{=}4$, shared baseline campaign with~\cite{li2026echoroute}), \texttt{LuckySpec-Prune} cuts distinct experts by $-43.2\%$ ($23.6 \to 13.4$, $0\%$ starved) and increases decode throughput by $+5.9\%$--$+12.3\%$ across HumanEval-164, MATH-100, and GSM8K-100 while preserving near-baseline accuracy ($89.0\%/68.0\%/96.0\%$ vs.\ $90.2\%/68.0\%/97.0\%$, outperforming \texttt{MoE-Spec (trunc., $B{=}14$)} on HumanEval and GSM8K while trailing $68/100$ vs.\ $69/100$ on MATH-100; note MATH-100 total decode time rose $350.20 \to 354.96\text{ s}$ alongside $8/8$ bidirectional item flips);
(2)~under a zero-training Q4 MTP drafter, \texttt{CoPrune+} and \texttt{DriftGuard+} (Corollary~\ref{cor:coprune_plus} + 16-byte GPU probe + \texttt{PivotTrunc}) lift standalone L4 Bilingual-14 decode gains to $+20.8\%$--$+33.0\%$ ($+5.6\%$ measured throughput from the 16-byte GPU probe vs.\ 1\,MiB CPU readback, with $99$ vs.\ $89$ relaxed tokens), achieving $93/100$ GSM8K and $89.0\%$ HumanEval in the full extended configuration;
(3)~under a restricted 5,120-slot expert cache on 24\,GiB L4 emulating partial-VRAM PCIe offload, \texttt{CoPrune-Cost} ($c_{\mathrm{res}}{=}0$) cuts PCIe misses by $-86.2\%$ within-run ($-80.0\%$ vs.\ independent unpruned $1.20$/layer) while maintaining $96\%$ GSM8K ($+10\text{ pp}$ over uniform $c_{\mathrm{res}}{=}1.0$ pruning); and under concurrent small-batch serving (first 4 or 8 Bilingual-14 prompts, single run per batch size), \texttt{Batch-CoPrune+} turns $B{=}8$ speculation from a $-10.9\%$ slowdown into a $+7.1\%$ gain over batch AR ($+20.1\%$ over unpruned speculation) at $95.8\%$ GSM8K-24.

\section{Related Work}
\label{sec:related}

\paragraph{Sparse Mixture-of-Experts Architectures.}
Conditional computation via sparsely-gated MoE layers scales parameter capacity with sublinear per-token compute~\cite{shazeer2017outrageously}. Subsequent architectures simplified routing to top-1/top-2 selection in Transformers~\cite{fedus2022switch,jiang2024mixtral} and moved toward ultra-sparse, fine-grained expert decompositions combining many small routed experts with always-on shared experts~\cite{deepseek2024v3,yang2025qwen3}. While low active-parameter ratios ($k/E \le 0.06$) make single-token autoregressive decoding memory-efficient, they amplify the union of experts fetched across parallel verification windows during speculative decoding.

\paragraph{Draft-Side Speculative Decoding and Serving Engines.}
Exact speculative decoding~\cite{leviathan2023speculative,chen2023accelerating} accelerates dense models by verifying multiple drafted tokens in one target forward pass. Subsequent methods improve acceptance length and draft efficiency via tree-structured verification~\cite{miao2024specinfer,chen2024sequoia}, parallel decoding heads~\cite{cai2024medusa}, feature-level dynamic draft trees~\cite{li2024eagle2,li2025eagle3}, block-diffusion parallel drafting~\cite{zlab2025dflash}, and native Multi-Token Prediction heads integrated into production serving engines~\cite{kwon2023vllm,zheng2024sglang,basalt2026,strata2026}. \textbf{LuckySpec} operates orthogonally on the verification pass and composes directly with native MTP, distilled MTP, block-diffusion drafters, and lossless tree verifiers (Table~\ref{tab:stacking}).

\paragraph{MoE Speculative Verification and Expert Pruning.}
Recent work addresses the MoE verification bottleneck from several complementary angles. \textbf{Cascade}~\cite{saxena2025cascade} adapts draft horizon $K$ and selectively toggles speculation without altering per-layer routing. \textbf{EcoSpec}~\cite{xie2026ecospec} performs cost-aware draft tree selection to increase expert reuse across candidates while keeping target verification unmodified. \textbf{MoE-Pruner}~\cite{xie2024moepruner} permanently prunes expert weights offline using calibration data, whereas \texttt{CoPrune} is training-free and keeps all $E$ experts intact across steps. \textbf{SpecMoE}~\cite{bang2026specmoe} pins hot experts statically for CPU-offloaded self-drafting. Our companion preprint~\cite{li2026echoroute} tackles draft latency (\texttt{LLR-MTP}) and strictly causal pre-routing working-set reuse (\texttt{EchoRoute}) without expert pruning, sharing the L4/Strata baseline campaign in Appendix~\ref{app:l4}. Most closely related is \textbf{MoE-Spec}~\cite{moespec2026}, which caps each layer to a global expert budget $B$ and (in \S 3.3) applies shortlist substitution to assign $k$ experts per token whenever $B \ge k$. \texttt{CoPrune} differs by explicitly protecting each token's original routed top-$\kmin$ experts without unrouted substitution, reusing window core experts at zero marginal weight-fetch cost, protecting boundary layers, and extending directly to heterogeneous VRAM/PCIe fetch costs and concurrent batch streams.

\paragraph{Relaxed and Judge-Based Speculative Verification.}
Relaxed acceptance verifiers accept semantically equivalent draft mismatches to extend verified spans. \textbf{Judge Decoding}~\cite{bachmann2025judge} and \textbf{AutoJudge}~\cite{garipov2025autojudge} train auxiliary classifiers on curated or mined trajectories, while training-free successors \textbf{FSD}~\cite{holsman2025fuzzy} and \textbf{JuDi}~\cite{sun2026judi} threshold draft-vs-target distributional divergence (JSD or KL). \texttt{DriftGuard} complements verification-time expert pruning with a deterministic bidirectional protected-vocabulary mask, an $O(1)$-state bounded clipped log-probability deficit ledger, and a match-skipping GPU probe; as disclosed in Section~\ref{sec:eval}, our empirical unshielded baselines evaluate single-step target-distribution proxies paired with \texttt{CoPrune} rather than the original draft-vs-target divergence implementations of FSD and JuDi.

\section{Conclusion and Limitations}
\label{sec:conclusion}

We characterized the expert-union memory wall in sparse MoE speculative verification and introduced \textbf{LuckySpec}, a training-free verification framework pairing core-anchored window-aware expert pruning (\texttt{CoPrune}/\texttt{CoPrune+}) with protected-vocabulary, deficit-bounded relaxed verification (\texttt{DriftGuard}/\texttt{DriftGuard+}). Across two C++/CUDA inference engines, two GPU architectures, and sparse MoE models spanning $128$--$512$ experts per layer, \texttt{CoPrune} consistently reduces routed-expert traffic while avoiding the outlier-token starvation observed under global top-$B$ truncation, and composes cleanly with stronger learned drafters, partial-VRAM expert caching, and small-batch speculative serving.

\paragraph{Limitations.}
First, because window-wide pruning aggregates routing weights across the verification window, an earlier verifier pick can depend on later draft tokens; \texttt{LuckySpec-Prune} is therefore an approximate verifier rather than an equivalence-preserving exact verifier, and relaxed verification introduces workload- and model-dependent accuracy trade-offs. Second, our empirical MoE-Spec comparisons evaluate the global top-$B$ truncation variant without shortlist substitution, and our unshielded relaxation controls evaluate target-distribution proxy rules rather than full draft-vs-target FSD/JuDi implementations. Third, the protected-vocabulary mask covers listed English, code, mathematical, and CJK categories and requires codepoint extension for other technical scripts. Finally, \texttt{CoPrune} targets the single-stream to small-batch bandwidth-bound regime ($B \cdot T \ll E/k$, evaluated up to $B{=}8$); at very large batch sizes where nearly all experts are active, compute rather than expert-weight bandwidth dominates.

{\small
\bibliographystyle{plain}
\bibliography{references}
}

\clearpage
\appendix

\section{Hyperparameter Presets and Reproducibility}
\label{app:configs}

\begin{table*}[b]
  \centering
  \scriptsize
  \setlength{\tabcolsep}{2.6pt}
  \caption{\textbf{Hyperparameter Presets for All Evaluated Configurations.} Main values apply to 125B (top-10 routing), with 35B (top-8) values in parentheses where they differ; Strata SM89 35B runs use identical 35B presets. ``Prot.\ ($h/t$)'' denotes protected leading/trailing boundary layers; ``Draft'' gives the 125B Basalt adaptive cumulative draft-probability floor (base / low; 35B uses engine defaults). For the two unshielded proxy baselines, passive ledger telemetry records $L_t$ with $\gamma{=}0.82$ without imposing a cap.}
  \label{tab:configs}
  \begin{tabular}{llccccccccccc}
    \toprule
    \textbf{Configuration} & \textbf{Pruner} & \textbf{$\kmin$/$B$} & \textbf{$\wmin$} & \textbf{Prot.} & \textbf{Red-Zone} & \textbf{$\tau_{\mathrm{sharp}}$} & \textbf{$\alpha$} & \textbf{$p_{\min}$} & \textbf{$R_{\max}$} & \textbf{$m_{\mathrm{consec}}$} & \textbf{$\Dmax$/$\gamma$} & \textbf{Draft} \\
    \midrule
    \texttt{LuckySpec-Prune} & \texttt{CoPrune} & $4$ ($3$) & $0.16$ ($0.18$) & $2/2$ & -- & -- & -- & -- & -- & -- & -- & default \\
    \texttt{LuckySpec-Full} ($\Dmax{=}3.0$) & \texttt{CoPrune} & $3$ ($2$) & $0.19$ ($0.20$) & $1/1$ & On & $0.95$ & $0.14$ & $0.040$ & $6$ & $2$ & $3.0/0.82$ & $0.34/0.20$ \\
    \texttt{LuckySpec-Full} ($\Dmax{=}5.5$) & \texttt{CoPrune} & $2$ & $0.22$ ($0.23$) & $1/1$ & On & $0.98$ & $0.06$ & $0.015$ & $12$ & $3$ & $5.5/0.85$ & $0.28/0.14$ \\
    \midrule
    \texttt{MoE-Spec (trunc., $B$)} & Top-$B$ & $19,16^*$ & -- & $0/0$ & -- & -- & -- & -- & -- & -- & -- & default \\
    \texttt{Target log-ratio} (unsh.) & \texttt{CoPrune} & $3$ ($2$) & $0.19$ ($0.20$) & $1/1$ & EOS/spec. & -- & \multicolumn{2}{c}{$\ln(p_y/p_d){\le}2.0$} & -- & -- & $\infty/(0.82)$ & default \\
    \texttt{Target prob.-floor} (unsh.) & \texttt{CoPrune} & $2$ & $0.22$ ($0.23$) & $1/1$ & EOS/spec. & -- & $0.04$ & $0.010$ & -- & -- & $\infty/(0.82)$ & default \\
    \bottomrule
  \end{tabular}
  \begin{minipage}{\textwidth}\vspace{3pt}\footnotesize
  $^{*}$Stacking evaluations (Table~\ref{tab:stacking}) additionally test \texttt{MoE-Spec (trunc., $B{=}14$) + DriftGuard} (125B) and $B{=}24$ (35B); L4 SM89 evaluations (Table~\ref{tab:l4_qwen4}) test $B{=}10$ ($N{=}2$) and $B{=}14$ ($N{=}4$).
  \end{minipage}
\end{table*}

Table~\ref{tab:configs} lists the exact pruning, gating, ledger, and adaptive-drafting hyperparameters used across all evaluated presets and baselines on both Blackwell SM120 (Basalt) and Ada Lovelace SM89 (Strata). All Python reference modules, unit tests, CUDA engine patches, plotting scripts, and archived per-item evaluation logs are publicly available at \url{https://github.com/larryllr/LuckySpec} (Zenodo archival DOI \texttt{10.5281/zenodo.25074813}).

\section{GPU Kernel Co-Design Details}
\label{app:kernels}

\paragraph{Single-CTA Window Planner and Zero-Skipping Combine.}
On Blackwell SM120 (Basalt), we implement \texttt{CoPrune} inside a single 256-thread CUDA block launched via Programmatic Dependent Launch (PDL) immediately after router top-$k$ writes. All $n = Tk \le 256$ token-expert entries reside in $12.3\,\mathrm{KiB}$ of shared memory, computing intra-token ranks, the window core union $\calE_{\mathrm{core}}$, aggregate utilities $U(e)$, the admission rule in Eq.~\eqref{eq:coprune_rule}, per-token weight renormalization, and deduplicated expert-group pointers in a single $<3\,\mu\text{s}$ kernel with zero host synchronization. Pruned entries are excluded from the grouped NVFP4 matrix-multiplication schedule, and the combine kernel skips zero-weight partial reads while triggering dependent next-layer weight prefetching. For dense-stack MoE implementations, pruned routing slots are marked with a sentinel index so expert gate/up and down projection thread blocks exit prior to loading expert weights.
The identical single-CTA 256-thread planner, sentinel slot exclusion in both warp-level ($T \le 4$) and block-level resident planners, and zero-weight-skipping vectorized combine kernel port directly into CUDA-Graph-captured Strata on Ada Lovelace SM89, supporting up to $64$ rows ($512$ entries) for small-batch \texttt{Batch-CoPrune+} and reading the per-layer VRAM residency mask for \texttt{CoPrune-Cost} with zero host synchronization.

\paragraph{Match-Skipping GPU Probe and \texttt{DriftGuard+} Refinements.}
Because roughly $80\%$ of draft tokens match the verifier's argmax pick ($d_t = y_t$) and never query Gates 2--5, our Basalt CUDA probe exits immediately in thread~0 on exact matches and runs a vectorized two-pass max/exp/rank reduction over all $V{=}248{,}320$ logits only on mismatched rows.
In \texttt{DriftGuard+} (implemented on Strata SM89), three zero-training refinements further remove host-to-device logit transfer overhead and protect arithmetic precision on pruned bonus rows:
(1)~\textbf{Red-Zone-First 16-Byte Single-CTA GPU Probe:} Gate~1 and context locks execute on CPU ($\sim 1\text{ ns}$) before launching any probe; on remaining mismatches, a single-CTA 256-thread CUDA kernel computes $(p_d, p_y, r_d, \Delta_{12})$ on-device and copies back only $16\text{ bytes}$ instead of a $1\text{ MiB}$ full-row FP32 host readback;
(2)~\textbf{Quantifier and $O(1)$ Math-Span Context Shield:} augments $\calR$ with $28$ English arithmetic quantifiers (\texttt{half}, \texttt{twice}, \texttt{total}, \texttt{remaining}, \dots; $|\calR|{=}17{,}699/248{,}320$ on Qwen4) and locks relaxation inside equation and $\backslash$\texttt{boxed}$\{\}$ spans via a 1-bit enter/exit state;
(3)~\textbf{Zero-Extra-Forward Pivot Truncation (\texttt{PivotTrunc}):} on a pruned bonus row ($a \ge 1$) where \texttt{CoPrune+} may perturb a near-tied argmax, if the probe's top-1/top-2 logit margin satisfies $\Delta_{12} < \tau_{\mathrm{piv}}$ and $y_a \in \calR$ (or the math-span lock is active), the verification window truncates to $a{-}1$ so the next round recomputes that critical token as an unpruned exact anchor ($k_{\min}(0){=}k$) without an extra forward pass.

\section{Extended Evaluations on Bandwidth-Constrained NVIDIA L4 (Strata)}
\label{app:l4}

\subsection{Qwen4-35B-A3B Under Native and Distilled MTP Drafters}
\label{sec:l4_strata}
\begin{figure*}[t]
  \centering
  \includegraphics[width=\textwidth]{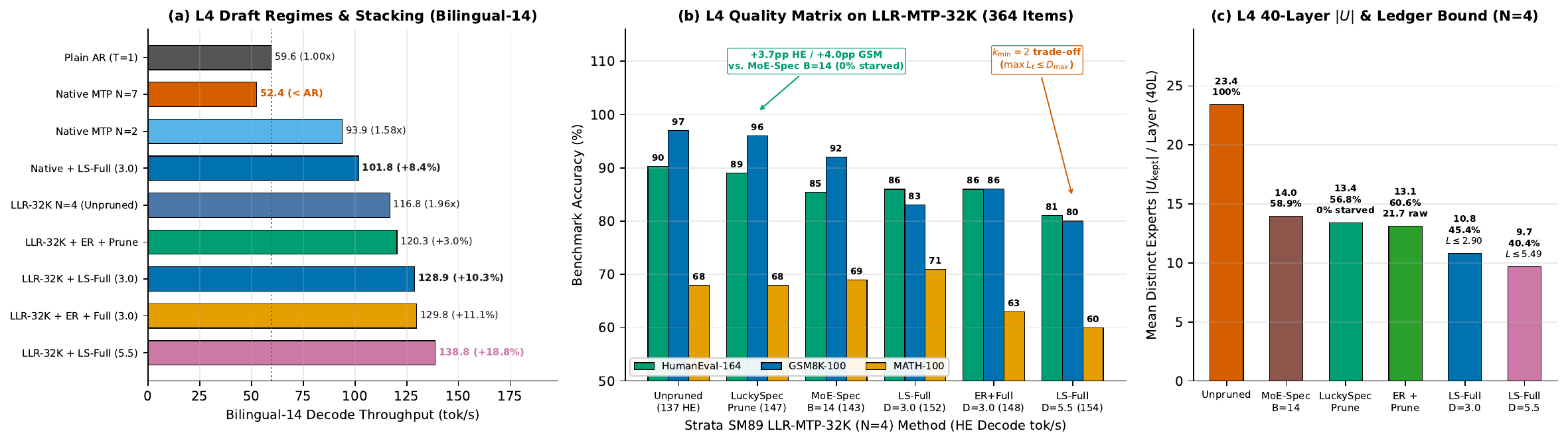}
  \caption{\textbf{Second Engine and Low-Bandwidth GPU: Qwen4-35B-A3B (\texttt{UD-Q4\_K\_M}, 256E) in Strata on NVIDIA L4 (24\,GiB GDDR6, SM89).} Plot labels abbreviate \texttt{LuckySpec} as \texttt{LS} and \texttt{EchoRoute} as \texttt{ER}. \emph{(a)} Bilingual-14 decode throughput: official 2.01\,GB native MTP drops below Plain AR ($59.6\text{ tok/s}$) at $N{\ge}6$ ($52.4\text{ tok/s}$ at $N{=}7$); stacking \texttt{LuckySpec} on distilled \texttt{LLR-MTP-32K} ($N{=}4$) reaches $128.9$--$138.8\text{ tok/s}$ ($2.16$--$2.33\times$ AR). \emph{(b)} Quality matrix across 364 graded items: \texttt{LuckySpec-Prune} improves decode throughput $+5.9\%$--$+12.3\%$ over unpruned \texttt{LLR-MTP-32K} and outperforms \texttt{MoE-Spec (trunc., $B{=}14$)} on HumanEval ($+3.7\text{ pp}$) and GSM8K ($+4.0\text{ pp}$, vs.\ $68/100$ vs.\ $69/100$ on MATH-100), while aggressive $\kmin{=}2$ relaxed presets trade accuracy for speed. \emph{(c)} 40-layer profiled distinct experts $|U_{\mathrm{kept}}|$ ($N{=}4$) and verified $\max L_t \le \Dmax$ bounds.}
  \label{fig:l4_strata}
\end{figure*}

Table~\ref{tab:l4_qwen4} and Figure~\ref{fig:l4_strata} evaluate \textbf{Qwen4-35B-A3B} (\texttt{UD-Q4\_K\_M}, $L{=}40, E{=}256$, top-$8{+}1$ shared, 11.52\,GiB host-cached Engram per-layer embedding (PLE)) in Strata on a 24\,GiB NVIDIA L4 (300\,GB/s, SM89) using the identical 35B presets from Table~\ref{tab:configs}.
\emph{Shared Campaign Provenance:} The L4/Strata Plain AR, Native MTP, distilled \texttt{LLR-MTP-32K}, and causal \texttt{EchoRoute} baseline rows in Table~\ref{tab:l4_qwen4} originate from the same experimental campaign shared with our companion preprint~\cite{li2026echoroute} (which focuses on draft-side \texttt{LLR-MTP} and strictly causal pre-routing \texttt{EchoRoute}, whereas this paper focuses on verification-side non-causal pruning and \texttt{DriftGuard}).

\begin{table*}[b]
  \centering
  \scriptsize
  \setlength{\tabcolsep}{2.6pt}
  \caption{\textbf{End-to-End Qwen4-35B-A3B (\texttt{UD-Q4\_K\_M}, 40L, 256E Top-$8{+}1$) in Strata on NVIDIA L4 (24\,GiB GDDR6, SM89).} Deterministic decoding ($T{=}0.0$, decode \texttt{tok/s}). Profiled 40-layer $|U_{\mathrm{kept}}|$ (\% of pre-pruning count) is measured on Bilingual-14; clean throughput is reported with profiler off. Peak ledger $\max L_t$ reports (HE-164 / MATH-100; $\dagger$: Bilingual-14 for standalone $N{=}2$). Bold indicates best accuracy or speed among modified methods in each regime. Plain AR, Native MTP, Unpruned \texttt{LLR-MTP-32K}, and \texttt{EchoRoute} rows share the same L4/Strata campaign with~\cite{li2026echoroute}.}
  \label{tab:l4_qwen4}
  \begin{tabular}{lrrrrrrr}
    \toprule
    \textbf{Verification / Routing Method} & \textbf{All-14} & \textbf{vs.\ AR} & \textbf{$|U_{\mathrm{kept}}|$} & \textbf{HE-164} & \textbf{GSM8K-100} & \textbf{MATH-100} & \textbf{$\max L_t$} \\
     & (tok/s) & ($\times$) & (\% raw) & (\% @ tok/s) & (\% @ tok/s) & (\% @ tok/s) & (HE / MATH) \\
    \midrule
    \multicolumn{8}{l}{\textit{Baseline and Native 248K-Vocab MTP Drafter (\texttt{Q8\_0}, $N{=}2$ unless noted)}} \\
    Plain AR ($T{=}1$, unmodified Strata) & 59.6 & $1.00\times$ & 8.0 (100) & -- & -- & -- & -- \\
    Unpruned Native MTP ($N{=}2$)$^\ddagger$ & 93.9 & $1.58\times$ & -- & -- & -- & -- & -- \\
    Unpruned Native MTP ($N{=}7$)$^\ddagger$ & 52.4 & $0.88\times$ & -- & -- & -- & -- & -- \\
    + MoE-Spec (trunc., $B{=}10$, $N{=}2$) & 95.9 & $1.61\times$ & -- & -- & -- & -- & -- \\
    + \texttt{LuckySpec-Prune} ($N{=}2$) & 96.2 & $1.61\times$ & -- & -- & -- & -- & -- \\
    + \texttt{LuckySpec-Full} ($\Dmax{=}3.0$, $N{=}2$) & \textbf{101.8} & $\mathbf{1.71\times}$ & -- & -- & -- & -- & 2.68$^\dagger$ \\
    \midrule
    \multicolumn{8}{l}{\textit{Distilled \texttt{LLR-MTP-32K} Drafter (Q4, $N{=}4, T{=}5$)}} \\
    Unpruned (\texttt{LLR-MTP-32K}) & 116.8 & $1.96\times$ & 23.4 (100) & 90.2 @ 137.1 & 97.0 @ 116.7 & 68.0 @ 134.2 & -- \\
    \texttt{EchoRoute (balanced)} & 119.4 & $2.00\times$ & 20.9 (--) & \textbf{90.2} @ 138.4 & \textbf{96.0} @ 124.4 & \textbf{71.0} @ 138.5 & -- \\
    MoE-Spec (trunc., $B{=}14$) & 119.1 & $2.00\times$ & 14.0 (58.9) & 85.4 @ 143.2 & 92.0 @ 131.4 & 69.0 @ 135.1 & -- \\
    \texttt{LuckySpec-Prune} & 114.8 & $1.93\times$ & 13.4 (56.8) & 89.0 @ 146.9 & \textbf{96.0} @ 131.0 & 68.0 @ 142.1 & -- \\
    \texttt{EchoRoute} + \texttt{LuckySpec-Prune} & 120.3 & $2.02\times$ & 13.1 (60.6)$^\ast$ & -- & -- & -- & -- \\
    \texttt{LuckySpec-Full} ($\Dmax{=}3.0$) & 128.9 & $2.16\times$ & 10.8 (45.4) & 86.0 @ 151.7 & 83.0 @ 138.4 & \textbf{71.0} @ 145.7 & 2.77 / 2.90 \\
    \texttt{EchoRoute} + \texttt{LuckySpec-Full} ($\Dmax{=}3.0$) & 129.8 & $2.18\times$ & 11.1 (51.3)$^\ast$ & 86.0 @ 148.2 & 86.0 @ 139.8 & 63.0 @ 145.8 & 2.92 / 2.97 \\
    \texttt{LuckySpec-Full} ($\Dmax{=}5.5$) & \textbf{138.8} & $\mathbf{2.33\times}$ & \textbf{9.7} (40.4) & 81.1 @ \textbf{153.7} & 80.0 @ \textbf{141.8} & 60.0 @ \textbf{151.2} & 5.49 / 5.39 \\
    \bottomrule
  \end{tabular}
  \begin{minipage}{\textwidth}\vspace{3pt}\footnotesize
  $^\ddagger$Intermediate unpruned Native MTP widths yield $72.7\text{ tok/s}$ ($1.22\times$ AR) at $N{=}4$ and $58.2\text{ tok/s}$ ($0.98\times$ AR) at $N{=}6$. $^\ast$Percentage relative to each run's post-\texttt{EchoRoute} pre-pruning expert union ($21.67$ and $21.62$ experts/layer vs.\ $23.42$ unpruned). All \texttt{LuckySpec} arms record $0.0\%$ starved tokens.
  \end{minipage}
\end{table*}

\paragraph{Amdahl's-Law Effect Across Draft Regimes.}
With the heavy 2.01\,GB official \texttt{Q8\_0} 248K-vocab MTP drafter, unpruned speculation peaks at $N{=}2$ ($93.9\text{ tok/s}$ vs.\ $59.6$ AR, $1.58\times$) and degrades monotonically as $N$ grows ($72.7$ at $N{=}4$, $58.2$ at $N{=}6$, $52.4$ at $N{=}7$, falling below Plain AR). Because sequential drafting and fixed non-MoE work dominate $N{=}2$ round time on L4, standalone \texttt{LuckySpec-Prune} adds $+2.5\%$ ($96.2\text{ tok/s}$) and \texttt{LuckySpec-Full} ($\Dmax{=}3.0$) adds $+8.4\%$ ($101.8\text{ tok/s}$, $\max L_t{=}2.68$; vs.\ $+2.2\%$ for \texttt{MoE-Spec (trunc., $B{=}10$)}). Replacing the 2.01\,GB drafter with the lightweight distilled 32K-vocab Q4 \texttt{LLR-MTP-32K} drafter unlocks wider $N{=}4$ windows ($116.8\text{ tok/s}$ Bilingual-14, $23.42$ experts/layer), exposing routed-expert verification as a primary bottleneck.

\paragraph{Graded Quality--Speed Matrix on \texttt{LLR-MTP-32K} ($N{=}4$, 364 Items).}
\texttt{LuckySpec-Prune} ($\kmin{=}3, \wmin{=}0.18$) cuts distinct experts by $-43.2\%$ ($23.61 \to 13.41$, $0.0\%$ starved) and raises decode throughput across all three graded tasks over unpruned \texttt{LLR-MTP-32K}: $+7.1\%$ on HumanEval-164 ($137.1 \to 146.9\text{ tok/s}$, wall $117.7 \to 125.3$) at $89.02\%$ ($146/164$ vs.\ $148/164$), $+5.9\%$ on MATH-100 ($134.22 \to 142.12\text{ tok/s}$, wall $125.8 \to 132.5$) with the same $68/100$ aggregate score ($8$ wrong$\to$right and $8$ right$\to$wrong per-item flips; total decode time rose from $350.20\text{ s}$ to $354.96\text{ s}$ due to longer outputs, $47{,}003 \to 50{,}448$ tokens), and $+12.3\%$ on GSM8K-100 ($116.7 \to 131.0\text{ tok/s}$) at $96/100$ vs.\ $97/100$. On Bilingual-14, a slight acceptance dip ($3.15 \to 2.99\text{ tok/win}$) leaves \texttt{LuckySpec-Prune} at $114.8\text{ tok/s}$ ($120.3\text{ tok/s}$ composed with causal \texttt{EchoRoute}). Relative to iso-expert \texttt{MoE-Spec (trunc., $B{=}14$)} ($13.98$ experts, $0.001\%$ starved), \texttt{LuckySpec-Prune} scores higher on HumanEval ($89.0\%$ vs.\ $85.4\%$, $+3.65\text{ pp}$) and GSM8K ($96.0\%$ vs.\ $92.0\%$, $+4.0\text{ pp}$) while trailing by one item on MATH-100 ($68/100$ vs.\ $69/100$).

\paragraph{Relaxed Presets and Orthogonal \texttt{EchoRoute} Composition.}
\texttt{LuckySpec-Full} cuts experts to $10.82$ ($\Dmax{=}3.0$) and $9.69$ ($\Dmax{=}5.5$) with $0.0\%$ starvation while enforcing $\max L_t \le \Dmax$ across all suites ($\le 2.90$ and $\le 5.49$), reaching $128.9$--$138.8\text{ tok/s}$ on Bilingual-14 ($2.16$--$2.33\times$ AR; wall $115.3$--$125.2\text{ tok/s}$) at steeper accuracy trade-offs on 4-bit Qwen4-35B ($86.0\%/83\%/71\%$ at $\Dmax{=}3.0$; $81.1\%/80\%/60\%$ at $\Dmax{=}5.5$). Composing \texttt{EchoRoute (balanced)} with \texttt{LuckySpec-Full} ($\Dmax{=}3.0$) reaches $129.8\text{ tok/s}$ on Bilingual-14 ($+9.7\%$ retained token-expert pairs, $25.67 \to 28.17$) and recovers $+3\text{ pp}$ on GSM8K ($83\% \to 86\%$) while lowering MATH-100 ($71\% \to 63\%$).

\subsection{Zero-Training Extensions: \texttt{CoPrune+}, \texttt{DriftGuard+}, Partial-VRAM Offload, and Small-Batch Serving}
\label{sec:l4_ext}
\begin{figure*}[t]
  \centering
  \includegraphics[width=\textwidth]{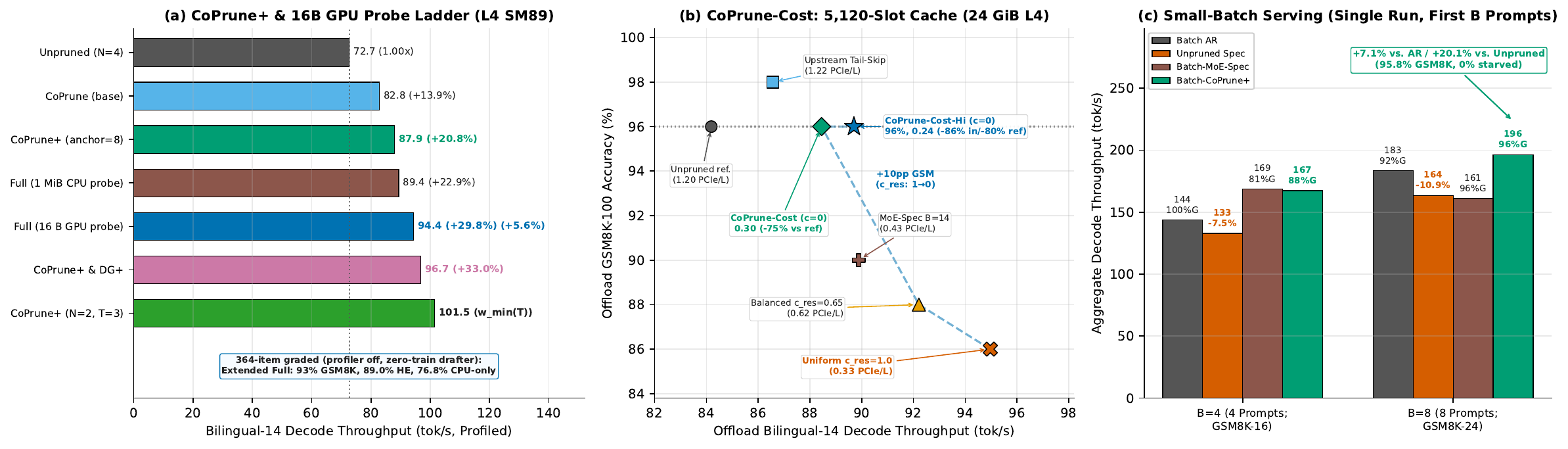}
  \caption{\textbf{Zero-Training \texttt{CoPrune+} and \texttt{DriftGuard+} Extensions on 24\,GiB NVIDIA L4 (SM89, Qwen4-35B-A3B, Native Q4 MTP + 32K Vocab).} Plot labels abbreviate \texttt{DriftGuard+} as \texttt{DG+}. \emph{(a)} Bilingual-14 decode progression: \texttt{CoPrune+} lifts standalone gain to $+20.8\%$, the 16-byte single-CTA GPU probe adds $+5.6\%$ measured throughput over 1\,MiB CPU readback ($99$ vs.\ $89$ relaxed tokens), and \texttt{CoPrune+} with \texttt{DriftGuard+} reaches $+33.0\%$ ($96.7\text{ tok/s}$); on the 364-item graded suite, the extended full configuration scores $93\%$ GSM8K and $89.0\%$ HumanEval. \emph{(b)} Under a restricted 5,120-slot expert cache on 24\,GiB L4, setting $c_{\mathrm{res}}$ from $1.0 \to 0.0$ (\texttt{CoPrune-Cost-Hi}) recovers $+10\text{ pp}$ GSM8K ($86\% \to 96\%$) while cutting PCIe misses to $0.24$/layer ($-86.2\%$ within-run, $-80.0\%$ vs.\ unpruned $1.20$). \emph{(c)} Concurrent small-batch serving (first 4 or 8 Bilingual-14 prompts, single run per batch size): unpruned speculation slows down $-7.5\%$ ($B{=}4$) and $-10.9\%$ ($B{=}8$), whereas \texttt{Batch-CoPrune+} turns $B{=}8$ into $+7.1\%$ over batch AR ($+20.1\%$ over unpruned) at $95.8\%$ GSM8K.}
  \label{fig:l4_ext}
\end{figure*}

To evaluate Corollary~\ref{cor:coprune_plus} and \texttt{DriftGuard+} independently of distilled drafters under a zero-training drafter (native Q4 MTP with a static 32K vocabulary and uniform unprofiled expert residency in Strata), Tables~\ref{tab:l4_ext_core}--\ref{tab:l4_ext_serve} and Figure~\ref{fig:l4_ext} examine three deployment regimes on our 24\,GiB NVIDIA L4.

\paragraph{\texttt{CoPrune+} and 16-Byte GPU Probe Ablations with 364-Item Graded Suite.}
On Bilingual-14 ($N{=}4$, profiled), upgrading base \texttt{CoPrune} ($82.8\text{ tok/s}$, $+13.9\%$, $13.56$ experts) to \texttt{CoPrune+} ($k_{\mathrm{anc}}{=}8$ exact anchor, decaying tail $[8,2,2,1,1]$, $\lambda{=}0.75$, QSA $+1$) raises decode throughput to $87.9\text{ tok/s}$ ($+20.8\%$ decode / $+25.5\%$ wall) while lowering distinct experts to $12.65$ ($52.2\%$ raw) and window calls by $-10.2\%$. Replacing 1\,MiB CPU logits readback ($89.4\text{ tok/s}$) with the 16-byte single-CTA GPU probe yields $+5.6\%$ higher measured decode throughput ($94.4\text{ tok/s}$, $0$ CPU probes); because the two A/B runs relaxed-accepted $99$ vs.\ $89$ tokens ($\max L_t{=}2.59$ vs.\ $2.48$), they are not token-identical. Combining \texttt{CoPrune+} with \texttt{DriftGuard+} reaches $96.7\text{ tok/s}$ ($+33.0\%$ decode / $+38.7\%$ wall, $11.15$ experts, $\max L_t{=}2.65$) while halving relaxation rate ($4.58\% \to 2.32\%$). Window-length scaling $\wmin(T)$ holds $|U_{\mathrm{kept}}|$ bounded across $N{\in}\{2,4,6\}$ ($10.86, 12.65, 14.30$ vs.\ $16.94, 24.22, 30.87$ raw, reaching $101.5\text{ tok/s}$ at $N{=}2$). Across all $364$ graded items (profiler off), \texttt{CoPrune+ Safe} ($k_{\mathrm{anc}}{=}8, \kmin{=}3, k_{\mathrm{tail}}{=}2, \wmin{=}0.18$) achieves $91\%$ GSM8K-100, $89.63\%$ HumanEval-164 ($147/164$ at $110.3\text{ tok/s}$), and $77\%$ MATH-100; the full extended configuration (\texttt{LuckySpec-Ext Full}: $k_{\mathrm{anc}}{=}8, \kmin{=}3, k_{\mathrm{tail}}{=}1, \wmin{=}0.22$, \texttt{DriftGuard+} with \texttt{PivotTrunc} $\tau_{\mathrm{piv}}{=}1.2$, $2{,}568$ pivot truncations, $76.8\%$ CPU-only short-circuit rate, $70{,}078$ GPU probes, $0$ CPU probes, $\max L_t{=}2.98 \le 3.0$) achieves $93/100$ ($93.0\%$) on GSM8K-100, $89.02\%$ on HumanEval ($146/164$), and $76\%$ on MATH-100 (compared with $83/100$ GSM8K for Table~\ref{tab:l4_qwen4}'s base distilled-drafter \texttt{LuckySpec-Full}, a $+10.0\text{ pp}$ difference between two full configurations differing jointly in drafter, pruning schedule, and verifier settings, and $91/100$ for same-drafter \texttt{CoPrune+ Safe}).

\paragraph{\texttt{CoPrune-Cost} Under Restricted 5,120-Slot Cache Offload (24\,GiB L4).}
Restricting Strata's VRAM expert cache on our 24\,GiB NVIDIA L4 to $5{,}120$ slots ($\sim 50\%$ of the 40-layer Qwen4-35B expert table, with Strata's default rank-7 tail skip disabled) emulates partial-VRAM PCIe offload and incurs $1.20$ PCIe expert misses/layer/window for the independent unpruned reference ($84.2\text{ tok/s}$ Bilingual-14, $96\%$ GSM8K-100 vs.\ $58.3\text{ tok/s}$ AR). Uniform pruning ($c_{\mathrm{res}}{=}1.0$) pushes Bilingual-14 to $95.0\text{ tok/s}$ ($0.33$ misses: $-84.0\%$ within-run from $2.06$, $-72.5\%$ vs.\ unpruned $1.20$) but drops GSM8K to $86\%$, and \texttt{MoE-Spec (trunc., $B{=}14$)} drops GSM8K to $90\%$ ($89.9\text{ tok/s}$, $0.43$ misses: $-72.3\%$ within-run, $-64.2\%$ vs.\ unpruned). Setting $c_{\mathrm{res}}{=}0.0$ (\texttt{CoPrune-Cost}) admits VRAM-resident experts at zero PCIe penalty and recovers $+10.0\text{ pp}$ GSM8K ($96/100$) while cutting PCIe misses to $0.30$ ($-80.8\%$ within-run from $1.56$; $-75.0\%$ vs.\ unpruned $1.20$); \texttt{CoPrune-Cost-Hi} matches \texttt{MoE-Spec $B{=}14$} speed ($89.7$ vs.\ $89.9\text{ tok/s}$) with $0.24$ misses ($-86.2\%$ within-run from $1.74$; $-80.0\%$ vs.\ unpruned $1.20$), $+6.0\text{ pp}$ higher GSM8K ($96\%$ vs.\ $90\%$), and $0.0\%$ starvation. By contrast, Strata's upstream rank-7 tail-skip baseline leaves PCIe misses unpruned ($1.22$/layer, $86.6\text{ tok/s}$, $98\%$ GSM8K).

\paragraph{\texttt{Batch-CoPrune+} for Small-Batch Concurrent Serving ($B{\in}\{4,8\}$).}
Under Strata's concurrent batched speculative scheduler (evaluating aggregate throughput on the first $B$ prompts of Bilingual-14 in a single run per batch size, alongside graded GSM8K-16 at $B{=}4$ and GSM8K-24 at $B{=}8$), unpruned speculation suffers \emph{negative} speedup relative to batch AR due to cross-stream expert-union inflation ($30.8$ and $35.2$ experts/layer): $-7.5\%$ at $B{=}4$ ($143.6 \to 132.9\text{ tok/s}$) and $-10.9\%$ at $B{=}8$ ($183.5 \to 163.5\text{ tok/s}$). \texttt{Batch-MoE-Spec} ($B{=}33$) remains slower than AR at $B{=}8$ ($161.0\text{ tok/s}$, $-12.2\%$) and drops $B{=}4$ GSM8K-16 to $81.2\%$. \texttt{Batch-CoPrune+} cuts $B{=}8$ distinct experts by $-45.1\%$ ($35.5 \to 19.5$, $0.0\%$ starved), turning $B{=}8$ into a $+7.1\%$ gain over batch AR ($183.5 \to 196.4\text{ tok/s}$, $+20.1\%$ over unpruned speculation; wall $113.3 \to 134.0$) while matching unpruned GSM8K-24 at $23/24$ ($95.8\%$, $186.6$ vs.\ $165.5\text{ tok/s}$ AR, $+12.8\%$); at $B{=}4$, exact-anchor \texttt{Batch-CoPrune+} ($k_{\mathrm{anc}}{=}8, \kmin{=}1$) reaches $167.4\text{ tok/s}$ ($+16.6\%$ vs.\ AR, $+26.0\%$ vs.\ unpruned) with $14/16$ ($87.5\%$) GSM8K (vs.\ $13/16$ for \texttt{Batch-MoE-Spec} and $12/16$ with $k_{\mathrm{anc}}{=}5$).

\begin{table*}[b]
  \centering
  \scriptsize
  \setlength{\tabcolsep}{3.0pt}
  \caption{\textbf{Zero-Training \texttt{CoPrune+} and \texttt{DriftGuard+} Core Ablations and 364-Item Graded Suite on 24\,GiB NVIDIA L4 (SM89, Qwen4-35B-A3B \texttt{UD-Q4\_K\_M}, Strata, Native Q4 MTP + Static 32K Vocab, $B{=}1, N{=}4$).} Bilingual-14 progression runs have per-layer profiling enabled; the bottom two rows run the 364-item graded suite with profiler off. Bold indicates best metric among pruned configurations.}
  \label{tab:l4_ext_core}
  \begin{tabular}{lrrrrrrr}
    \toprule
    \textbf{Method (Key Parameters)} & \textbf{All-14} & \textbf{vs.\ Base} & \textbf{$|U_{\mathrm{kept}}|$} & \textbf{Probe / Guard} & \textbf{GSM8K-100} & \textbf{HE-164} & \textbf{MATH-100$^\dagger$} \\
     & (Dec/Wall) & (decode) & (\% raw) & Telemetry & (\% @ tok/s) & (\% @ tok/s) & (\% @ tok/s) \\
    \midrule
    Unpruned ($N{=}4$, profiled) & 72.7 / 64.9 & $1.00\times$ & 23.6 (100\%) & -- & -- & -- & -- \\
    \texttt{CoPrune} (base) & 82.8 / 74.2 & $+13.9\%$ & 13.6 (56.1\%) & -- & -- & -- & -- \\
    \texttt{CoPrune+} (anchor $8$, $\lambda{=}0.75$) & 87.9 / 81.4 & $+20.8\%$ & 12.7 (52.2\%) & $-10.2\%$ calls & -- & -- & -- \\
    Full (1\,MiB CPU probe) & 89.4 / 83.6 & $+22.9\%$ & -- & 585 CPU, 89 relaxed & -- & -- & -- \\
    Full (16\,B GPU probe) & 94.4 / 87.9 & $+29.8\%$ & -- & 596 GPU, 99 relaxed & -- & -- & -- \\
    \texttt{CoPrune+} + \texttt{DriftGuard+} (prof.) & \textbf{96.7 / 90.0} & $\mathbf{+33.0\%}$ & \textbf{11.2} (45.3\%) & 71.8\% CPU-only & -- & -- & -- \\
    \midrule
    \texttt{CoPrune+ Safe} (364-item, clean) & 87.2 / 78.0 & $+19.9\%$ & -- & 0\% relaxed & 91.0 @ \textbf{102.3} & \textbf{89.6} @ \textbf{110.3} & \textbf{77.0} @ \textbf{103.3} \\
    \texttt{LuckySpec-Ext Full} (clean) & 89.7 / 83.0 & $+23.4\%$ & -- & 2,568 pivots, $L{\le}2.98$ & \textbf{93.0} @ 98.8 & 89.0 @ 106.4 & 76.0 @ 97.9 \\
    \bottomrule
  \end{tabular}
  \begin{minipage}{\textwidth}\vspace{3pt}\footnotesize
  $^\dagger$Grades MATH-100 with symbolic equivalence (\texttt{sympy}), whereas Table~\ref{tab:l4_qwen4} used string-normalized exact matching; GSM8K-100 and HumanEval-164 use identical graders across both tables. Clean \texttt{LuckySpec-Ext Full} records $70{,}078$ GPU probes, $0$ CPU probes, $1.69\%$ relaxed tokens, and $76.8\%$ CPU-only short-circuiting ($19{,}248$ red-zone + $10{,}456$ math-span blocks). All \texttt{CoPrune+} arms record $0.0\%$ starved tokens.
  \end{minipage}
\end{table*}

\begin{table*}[t]
  \centering
  \footnotesize
  \setlength{\tabcolsep}{2.6pt}
  \caption{\textbf{Partial-VRAM Cache Offload Emulation and Small-Batch Concurrent Serving on 24\,GiB NVIDIA L4 (SM89, Qwen4-35B-A3B, Strata).} \textbf{Top:} Emulated partial-VRAM PCIe offload via a restricted 5,120-slot expert cache on 24\,GiB L4 (default tail skip disabled unless noted); PCIe column reports kept/pre-pruning misses (within-run \% / vs.\ unpruned $1.20$). \textbf{Bottom:} Small-batch concurrent serving reporting aggregate decode/wall \texttt{tok/s} on the first $B{\in}\{4,8\}$ Bilingual-14 prompts (single run per batch size) plus graded GSM8K-16 ($B{=}4$) and GSM8K-24 ($B{=}8$). Bold indicates best metric among pruned methods within each sub-panel.}
  \label{tab:l4_ext_serve}
  \begin{tabular}{lrrrrr}
    \toprule
    \textbf{Method (Key Parameters)} & \textbf{Throughput$^\ddagger$} & \textbf{vs.\ Base} & \textbf{$|U_{\mathrm{kept}}|$} & \textbf{PCIe Misses /} & \textbf{GSM8K} \\
     & (Dec / Wall) & (decode) & (\% raw) & \textbf{Starvation} & (\% @ tok/s) \\
    \midrule
    \multicolumn{6}{l}{\textit{\textbf{Partial-VRAM Offload Emulation} (24\,GiB L4, Restricted 5,120-Slot Cache, $B{=}1, N{=}4$)}} \\
    Plain AR ($T{=}1$) & 58.3 / 52.2 & $0.69\times$ & -- & -- & -- \\
    Unpruned ($N{=}4$, tail skip off) & 84.2 / 76.6 & $1.00\times$ & 24.2 (100\%) & 1.20 / 1.20 (ref.) & 96.0 @ 92.5 \\
    Upstream tail-skip baseline & 86.6 / 78.9 & $+2.8\%$ & 24.2 (100\%) & 1.22 / 1.22 ($+1.7\%$) & 98.0 @ 94.2 \\
    \texttt{MoE-Spec (trunc., $B{=}14$)} & 89.9 / 81.8 & $+6.8\%$ & 14.0 (57.3\%) & 0.43/1.55 ($-72.3/{-}64.2\%$) & 90.0 @ 101.0 \\
    \texttt{CoPrune} Uniform ($c_{\mathrm{res}}{=}1.0$) & \textbf{95.0 / 87.5} & $\mathbf{+12.8\%}$ & \textbf{8.9} (35.9\%) & 0.33/2.06 ($-84.0/{-}72.5\%$) & 86.0 @ \textbf{106.0} \\
    \texttt{CoPrune-Cost} ($c_{\mathrm{res}}{=}0.0$) & 88.5 / 81.6 & $+5.1\%$ & 23.0 (94.8\%) & 0.30/1.56 ($-80.8/{-}75.0\%$) & \textbf{96.0} @ 93.8 \\
    \texttt{CoPrune-Cost-Hi} ($c_{\mathrm{res}}{=}0.0, \wmin{=}0.40$) & 89.7 / 82.9 & $+6.5\%$ & 22.8 (93.8\%) & \textbf{0.24}/1.74 ($\mathbf{-86.2/{-}80.0\%}$) & \textbf{96.0} @ 93.0 \\
    \midrule
    \multicolumn{6}{l}{\textit{\textbf{Small-Batch Concurrent Serving} (First $B$ Prompts of Bilingual-14, Single Run; Graded GSM8K-16/24)}} \\
    $B{=}4$ Batch AR & 143.6 / 92.6 & $1.00\times$ & -- & -- & 100.0 (16/16) @ 130 \\
    $B{=}4$ Unpruned Spec & 132.9 / 89.8 & $-7.5\%$ & 30.8 (100\%) & -- & 100.0 (16/16) @ 151 \\
    $B{=}4$ \texttt{Batch-MoE-Spec} ($B{=}20$) & \textbf{168.8} / 115.4 & $\mathbf{+17.5\%}$ & \textbf{18.9} (59.8\%) & 0.011\% starved & 81.2 (13/16) @ \textbf{164} \\
    $B{=}4$ \texttt{Batch-CoPrune+} ($k_{\mathrm{anc}}{=}8, \kmin{=}1$) & 167.4 / \textbf{118.6} & $+16.6\%$ & 19.6 (70.5\%) & \textbf{0.0\%} starved & \textbf{87.5} (14/16) @ 157 \\
    \cmidrule(lr){1-6}
    $B{=}8$ Batch AR & 183.5 / 113.3 & $1.00\times$ & -- & -- & 91.7 (22/24) @ 165 \\
    $B{=}8$ Unpruned Spec & 163.5 / 111.1 & $-10.9\%$ & 35.2 (100\%) & -- & 95.8 (23/24) @ 161 \\
    $B{=}8$ \texttt{Batch-MoE-Spec} ($B{=}33$) & 161.0 / 109.3 & $-12.2\%$ & 29.3 (85.2\%) & 0.0\% starved & \textbf{95.8} (23/24) @ 159 \\
    $B{=}8$ \texttt{Batch-CoPrune+} ($k_{\mathrm{anc}}{=}5, \kmin{=}2$) & \textbf{196.4 / 134.0} & $\mathbf{+7.1\%}$ & \textbf{19.5} (54.9\%) & \textbf{0.0\%} starved & \textbf{95.8} (23/24) @ \textbf{187} \\
    \bottomrule
  \end{tabular}
  \begin{minipage}{\textwidth}\vspace{3pt}\footnotesize
  $^\ddagger$Offload panel reports full Bilingual-14 throughput; small-batch panel reports single-run aggregate throughput on the first 4 ($B{=}4$) or first 8 ($B{=}8$) prompts of Bilingual-14. An intermediate offload point ($c_{\mathrm{res}}{=}0.65$) achieves $92.2\text{ tok/s}$ and $88\%$ GSM8K (Figure~\ref{fig:l4_ext}b). All \texttt{CoPrune-Cost} and \texttt{Batch-CoPrune+} arms record $0.0\%$ starved tokens.
  \end{minipage}
\end{table*}

\end{document}